\documentclass[10pt,twocolumn]{article}

\usepackage[margin=1.8cm,columnsep=0.65cm]{geometry}
\usepackage[T1]{fontenc}
\usepackage{newtxtext,newtxmath}
\usepackage{microtype}
\usepackage{graphicx}
\usepackage{float}
\usepackage{placeins}
\usepackage{booktabs}
\usepackage{longtable}
\usepackage{tabularx}
\usepackage{array}
\usepackage{siunitx}
\usepackage{xcolor}
\usepackage{enumitem}
\usepackage[super,sort&compress]{natbib}
\usepackage[hidelinks]{hyperref}
\usepackage{xurl}%
\usepackage[nameinlink,capitalise]{cleveref}

\newcommand{\kappaTC}{\ensuremath{\kappa}}
\newcommand{\unitk}{\si{\watt\per\metre\per\kelvin}}
\newcommand{\polycosci}{PolyCoSci}
\newcommand{\PIoneM}{PI1M}
\newcommand{\papertitle}{PolyCoSci: A Recurrent Agent Harness for Polymer Discovery with Molecular Dynamics}

\hypersetup{
  pdftitle={PolyCoSci: A Recurrent Agent Harness for Polymer Discovery with Molecular Dynamics},
  pdfsubject={Agentic polymer discovery with molecular-dynamics feedback},
  pdfkeywords={AI for materials discovery, polymers, aramids, polyimides, thermal conductivity, molecular dynamics, graph neural network, Model Context Protocol}
}

\title{\papertitle}
\author{Guoyue Xu\textsuperscript{1}, Renzheng Zhang\textsuperscript{1}, Yuhan Liu\textsuperscript{2}, Sobin Alosious\textsuperscript{1,3,5}, Mengzhao Jia\textsuperscript{4},\\ Zehong Wang\textsuperscript{4}, Qian Ouyang\textsuperscript{4}, Yanfang (Fanny) Ye\textsuperscript{4}, Meng Jiang\textsuperscript{4,5}, and Tengfei Luo\textsuperscript{1,5,6,*}\\[0.5em]
{\small\textsuperscript{1}Department of Aerospace and Mechanical Engineering, University of Notre Dame, Notre Dame, IN 46556, USA}\\
{\small\textsuperscript{2}Department of Chemistry and Biochemistry, University of Notre Dame, Notre Dame, IN 46556, USA}\\
{\small\textsuperscript{3}Department of Mechanical Engineering, Massachusetts Institute of Technology, Cambridge, MA 02139, USA}\\
{\small\textsuperscript{4}Department of Computer Science and Engineering, University of Notre Dame, Notre Dame, IN 46556, USA}\\
{\small\textsuperscript{5}Lucy Family Institute for Data and Society, University of Notre Dame, Notre Dame, IN 46556, USA}\\
{\small\textsuperscript{6}Department of Chemical and Biomolecular Engineering, University of Notre Dame, Notre Dame, IN 46556, USA}\\[0.3em]
{\small\textsuperscript{*}Corresponding author. E-mail: tluo@nd.edu}}
\date{}

\begin{document}

\twocolumn[
\begin{@twocolumnfalse}
\maketitle
\begin{abstract}
 Polymers are widely used in thermal applications, but most amorphous polymers have low thermal conductivities in the range of 0.1 to 0.5~\unitk{}. The chemical space of candidate polymers is enormous, and physical simulation predictions, e.g., molecular dynamics (MD), cost significant time and computational resources. A practical MD campaign can therefore sample only a small fraction of the search space. To choose where to sample, experts use their knowledge and intuition of structure-property relationships to select a polymer family. MD simulations can then be used to decide whether to keep searching that family or switch to another. Here, we present \polycosci{}, a recurrent agent harness in which a large language model (LLM) agent starts each search round from the results of earlier rounds, mimicking what a domain expert would do. In each round, the agent defines a candidate polymer family with a substructure query and selects a batch of polymers ranked by a graph neural network (GNN) trained on MD data. It then revises its search from categorical MD outcomes, which indicate whether each result is above, near, or below a set target. We ran two independent campaigns, each with four thermal-conductivity targets from 0.45 to 0.60~\unitk{} and a budget of 80 MD evaluations. The agent cleared all four targets with 27 and 30 evaluations, respectively. In the first campaign, it explored aramids in all three rounds, and 12 of its 27 candidates were at or above 0.45~\unitk{}, whereas none of 30 randomly selected polymers was. In the second, it explored para-aramids for three rounds without clearing 0.50~\unitk{}, then switched to rigid-rod polyimides and cleared the remaining targets in one round. As a control for this switch, we continued down the GNN ranking of the para-aramid family without the agent. None of the 26 further candidates cleared the 0.55~\unitk{} target. Because the harness recorded each query, batch, and rationale before MD, the record shows how the agent made these search decisions. The same harness may be applied to other materials, properties, and simulation protocols.

\end{abstract}
\vspace{0.6em}
\end{@twocolumnfalse}
]

\section{Introduction}
\label{sec:intro}

\begin{figure*}[!t]
    \centering
    \includegraphics[width=0.98\textwidth]{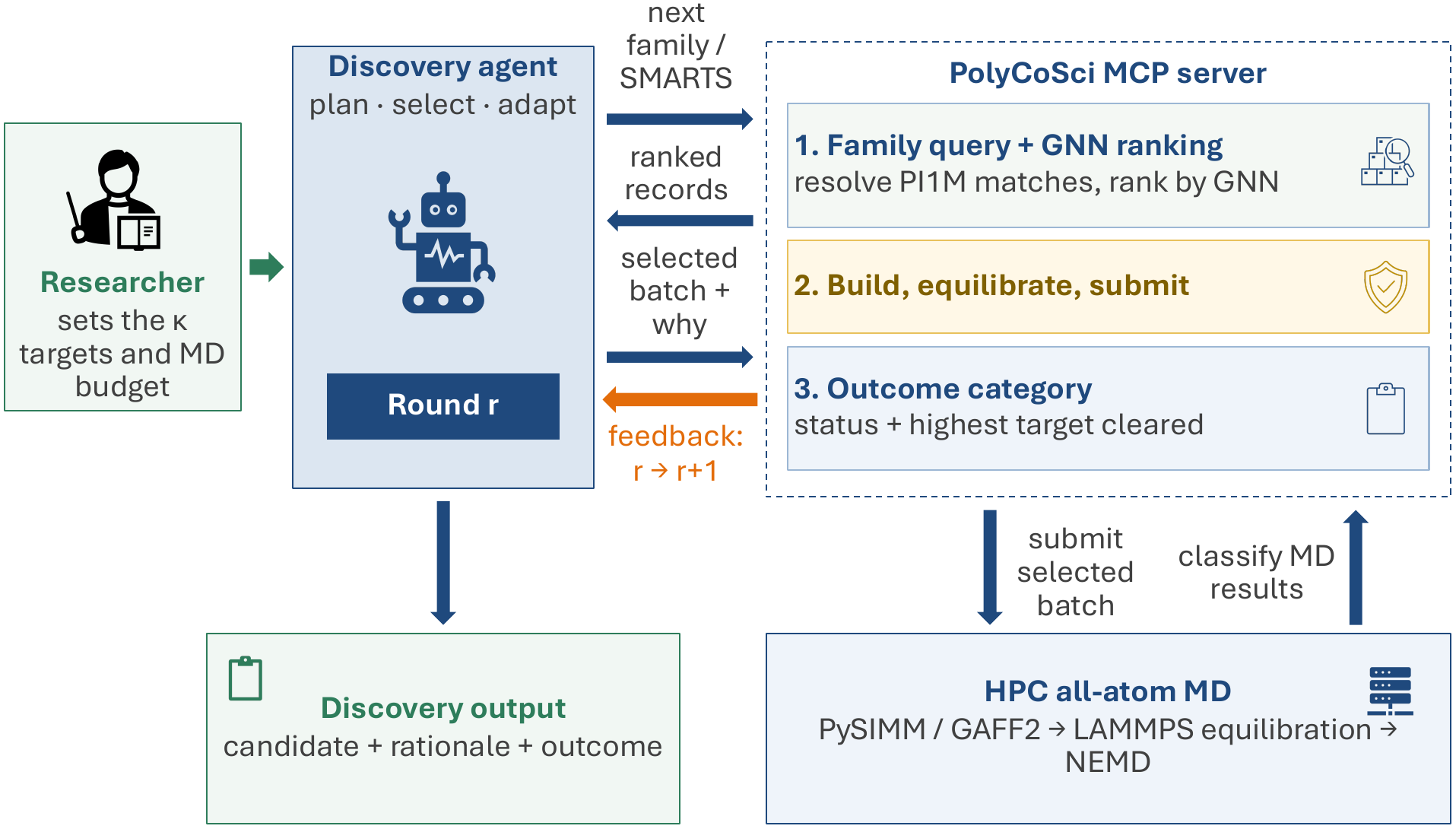}
    \caption{The \polycosci{} recurrent agent harness. The researcher sets the thermal-conductivity targets and simulation budget. In each round the agent session reads the record of earlier rounds, writes a molecular-structure query, whose matches form the candidate family, and selects the batch. The Model Context Protocol (MCP) server resolves the query in \PIoneM{}, returns GNN rankings, and sends the selected candidates to ADEPT for all-atom MD. Categorical outcomes return to the agent and guide the next family and batch. SMARTS denotes the structure-query notation shown in the diagram, GNN denotes the graph neural network that ranks the family members, HPC denotes high-performance computing, and NEMD denotes nonequilibrium molecular dynamics.}
    \label{fig:sdl_loop}
\end{figure*}

Polymers are used in many thermal applications, such as electronic packaging, thermal interfaces, and heat exchangers, but most bulk amorphous polymers have thermal conductivity, \kappaTC{}, of 0.1 to 0.5~\unitk{} at room temperature, which limits heat removal in these applications.\cite{wei2021thermaltransport} Raising \kappaTC{} of neat polymers is difficult because disorder along the chains and weak van der Waals interactions between chains hinder thermal transport. In addition, \kappaTC{} depends on repeat-unit (monomer) chemistry as well as chain conformation and packing.\cite{wei2021thermaltransport,wei2019chainlength,hayashi2022radonpy} Synthesizing and testing a large number of polymers is costly. All-atom molecular dynamics (MD) offers a computational alternative. Because MD builds, packs, and equilibrates the chains, it captures both the repeat-unit chemistry and the packing of the chains in the solid. Open-source tools such as RadonPy and Automated molecular Dynamics Engine for Polymer simulaTions (ADEPT) automate the construction, equilibration, and evaluation of these molecular models.\cite{hayashi2022radonpy,alosious2026adept}

The chemical space of possible polymers is vast. This study focuses on \PIoneM, a virtual library of approximately one million hypothetical polymer repeat units.\cite{ma2020pi1m} One ADEPT equilibration and thermal-conductivity calculation costs about $1.4\times10^3$ core-hours (\cref{sec:methods}). At that cost, evaluating the whole library would require on the order of $10^9$ core-hours, so candidates must be prioritized before simulation. Ma et al. screened candidates with an MD-trained surrogate, and 80 of 89 subsequently evaluated polymers had MD-calculated thermal conductivities above 0.30~\unitk{}.\cite{ma2022mlhighthroughput} In a separate study, Ma et al. used a reinforcement-learning-guided generator to search for high-thermal-conductivity polymers and evaluated its designs with MD.\cite{ma2022rlpolymer} Active-learning and Bayesian-optimization studies also used MD results to refine candidate choices for polymer blends, polymers under strain, and broader polymer pools.\cite{xu2024polymerblend,nanjo2025spacier,zhang2025strainal,wu2025integrating,liu2026active} These studies used computational predictions and MD feedback to rank promising polymers. However, in each of them, an expert decided which part of the library to search and interpreted the MD results.

In other fields, artificial intelligence (AI) systems already choose candidates, test them, and use the results to choose the next ones. Self-driving laboratories link candidate selection to automated synthesis and characterization,\cite{abolhasani2023selfdriving,wang2025polybot,vriza2023sdlpolymer,xu2026sdllcst} and A-Lab used computational predictions and literature-derived synthesis plans to guide robotic inorganic synthesis.\cite{szymanski2023alab} In biology, the Virtual Lab used large language model (LLM) agents to design nanobodies that were then tested experimentally, and agent-planned gene-editing and biomedical experiments have also been validated in the laboratory.\cite{swanson2025virtuallab,qu2025crisprgpt,huang2026biomni} In chemistry, LLM agents such as Coscientist and ChemCrow have used step-by-step tool calls to plan syntheses and drive laboratory hardware,\cite{li2026molecularagents,boiko2023coscientist,bran2024chemcrow} and later agents have set up, run, and analyzed materials and molecular simulations.\cite{chaudhari2026matsciagent,campbell2026mdcrow,ding2026topolyagent}

In catalyst and alloy design, agents have revised their candidate choices using computational feedback, which ranges from stored data to new calculations (\cref{tab:agentic_workflows}). Iwasaki et al. used an LLM to choose the element set searched by a Bayesian-optimization loop, with candidates scored from a precomputed density functional theory (DFT) dataset.\cite{iwasaki2026adaptivespace} MASTER selected among 28 transition metals for target CO binding energies, scoring each selection against stored DFT values.\cite{rothfarb2026master} Catalyst-Agent chose catalyst materials and facets and modified their surfaces using adsorption energies from a machine-learned interatomic potential, and MAESTRO modified single-atom catalyst sites evaluated with the same kind of potential.\cite{chandrasekhar2026catalyst,mok2026maestro} With new calculations in the loop, Roy et al. adjusted an alloy composition using tensile strengths from MD.\cite{roy2026llmmd}

In polymer research, Polymer-Agent combines molecular generation with property prediction, but it does not check its proposals by simulation.\cite{nigam2026polymeragent} PolyJarvis runs and troubleshoots all-atom MD for a polymer the user supplies, using tools served through the Model Context Protocol (MCP), a standard interface through which an agent calls external software.\cite{zhao2026polyjarvis} In PolyJarvis, the user still decides what to simulate. A recent preprint applies an MCP-connected agent to individual polymer structures, scored by their interaction energy with insulin.\cite{otun2026insulin} Here, a chemistry family is the set of library structures that contain one molecular fragment, or substructure, such as an aromatic amide. Previous polymer agents have not used new MD results to decide which chemistry family to explore next (\cref{tab:agentic_workflows}). In these workflows, an expert decides which part of the library the surrogate ranks and, therefore, which candidates MD evaluates.

\begin{table*}[!t]
\centering
\footnotesize
\setlength{\tabcolsep}{5pt}
\renewcommand{\arraystretch}{1.2}
\caption{Agent-driven workflows for polymer and materials design, by what the agent decides, the evaluation it receives, and the space it searches. ML, RNN, and DFT denote machine learning, recurrent neural network, and density functional theory.}
\label{tab:agentic_workflows}
\begin{tabularx}{\textwidth}{@{}>{\raggedright\arraybackslash}p{2.7cm} >{\raggedright\arraybackslash}p{2.3cm} >{\raggedright\arraybackslash}X >{\raggedright\arraybackslash}X >{\raggedright\arraybackslash}X@{}}
\toprule
Work & Material & Agent decides & Feedback & Search space \\
\midrule
Catalyst-Agent\cite{chandrasekhar2026catalyst} & Catalysts & Materials, facets, and surfaces & ML interatomic potential & Screened catalyst pool \\
MAESTRO\cite{mok2026maestro} & Catalysts & Edits to catalyst sites & ML interatomic potential & Single-atom catalysts \\
MASTER\cite{rothfarb2026master} & Catalysts & Next transition metal & DFT adsorption energies & 28 transition metals \\
Iwasaki et al.\cite{iwasaki2026adaptivespace} & Alloys & Element sets & Precomputed DFT values & Alloys in a DFT dataset \\
Roy et al.\cite{roy2026llmmd} & Alloys & Alloy composition & MD tensile strength & Fe-Cr-Mn system \\
\midrule
Reinhart and Statt\cite{reinhart2024macromolecules} & Macromolecules & Monomer sequences & RNN surrogate trained on MD & Coarse-grained sequences \\
Polymer-Agent\cite{nigam2026polymeragent} & Polymers & Edits to polymer structures & ML property predictors & Generated structures \\
PolyJarvis\cite{zhao2026polyjarvis} & Polymers & MD setup for a given polymer & All-atom MD & User-supplied polymers \\
Otun\cite{otun2026insulin} & Polymers & Individual polymer structures & OpenMM interaction energy & Generated structures \\
\midrule
\textbf{PolyCoSci} & Polymers & Chemistry family (SMARTS query) and batch & Hit, boundary, or negative from new all-atom MD & 987,084 build-eligible \PIoneM{} repeat units \\
\bottomrule
\end{tabularx}
\end{table*}

Here, we present \polycosci{}, a recurrent agent harness that delegates family selection to an LLM agent working through an MCP server (\cref{fig:sdl_loop}). Given ordered thermal-conductivity targets and an MD budget, the agent formulates a SMARTS substructure query based on a structure-property hypothesis. The query specifies a pattern, such as an aromatic amide, and the matching \PIoneM{} repeat units form the candidate family. A graph neural network (GNN) trained on MD ranks the family members by predicted \kappaTC{}, and the agent selects a batch and writes a rationale for each candidate. ADEPT then builds and equilibrates an amorphous cell for each candidate and computes its \kappaTC{}. Each result returns to the agent as a hit, boundary, or negative label according to whether the value falls above, within, or below a band of $\pm$0.02~\unitk{} around the target. For example, a hit at 0.50~\unitk{} requires more than 0.52~\unitk{}. The agent then revises its hypothesis according to which structures cleared the target and writes the next query. The MCP server provides the search, ranking, and MD tools, and the harness records the queries, candidate batches, and selection rationales before each MD run.

Each query defines its own family, and successive queries can search one polymer class, such as aramids, through several overlapping families. We ran two campaigns with the same agent, each with four targets from 0.45 to 0.60~\unitk{} and a budget of 80 MD evaluations. The second was run independently of the first. Both cleared all four targets, with 27 and 30 evaluations. The first campaign refined its aramid families over three rounds. The second started with the family of poly(\emph{p}-phenylene terephthalamide) (PPTA) repeats. After three rounds without a hit at 0.50~\unitk{}, it switched to rigid-rod polyimides and cleared the remaining targets in one round. These results suggest that choosing which chemistry family to simulate next, a step that earlier polymer studies left to experts, may be delegated to an agent that reads categorical MD outcomes, with every choice recorded for review.

\section{Methods}
\label{sec:methods}

\subsection{The recurrent agent harness}

\polycosci{} paired the LLM agent with an MCP server (\cref{fig:sdl_loop} and Supporting Information, Section~S1). The server exposed tools for structure search over eligible \PIoneM{} records,\cite{ma2020pi1m} thermal-conductivity ranking within a family, and all-atom MD with ADEPT on a high-performance computing (HPC) cluster. Ranking used PolyGraphMT, the GNN thermal-conductivity model distributed with ADEPT.\cite{alosious2026adept} The agent wrote the family queries and chose the batches, and the server ran the corresponding searches, rankings, and MD calculations.

The agent worked through the server's tools and had no direct access to a file system, a shell, or the raw MD results. Before submitting each batch, the server stored its selected candidates and the agent's written rationales, and after the calculations it applied the classification rule in \cref{sec:methods_stats} to decide whether each MD result cleared a target.

In both campaigns the agent was Claude Opus 4.8 (\texttt{claude-opus-4-8}, Anthropic). Every round ran as a new session that started from the record of earlier rounds, which makes the harness recurrent.

\subsection{Agent workflow, campaign design, and controls}
\label{sec:methods_stats}

In each round, the agent formulated a structure-property hypothesis as a SMARTS substructure query, whose eligible library matches defined that round's candidate family. We group these families by their primary required linkage into aramids (aromatic amides) and polyimides (imide rings). Class labels describe families, so individual members can also carry other linkages, such as the imide rings in a few members of the PPTA family. The agent could revise the query after inspecting the number of matches and then inspect those matches ranked by the GNN. It selected each batch from these matches, guided by the ranking, and recorded a rationale for each candidate before the batch was sealed.

Both campaigns had the same task. Before the first MD submission, we set four ordered targets at 0.45, 0.50, 0.55, and 0.60~\unitk{}, with 0.60~\unitk{} as the final target. The budget was at most 80 candidate evaluations over eight rounds. The active target was the lowest one not yet cleared, and a campaign stopped when the final target was cleared or when its rounds or budget ran out.

Each candidate's MD-computed thermal conductivity was compared with the active target. For a target $t$ and boundary band $b=0.02$~\unitk{}, candidates with $\kappaTC<t-b$ were labeled negative, those with $t-b\leq\kappaTC\leq t+b$ boundary, and those with $\kappaTC>t+b$ hits. The value $t+b$ is the hit line of target $t$. After each round the server applied the same rule at every higher target, and the active target advanced past every target at which at least one candidate was a hit.

Between rounds, the harness provided the agent with a summary of earlier rounds and a list of the candidates in the preceding batch. The agent retrieved from the server the categorical outcome of each listed candidate (hit, boundary, or negative) and its highest cleared target. It compared structures across the outcome categories to revise its hypothesis and write the next family query. The target-relative categories were chosen to direct the agent's revisions toward structural features shared by candidates that cleared a target.

The second campaign was an independent run of the agent, with no access to the first campaign's record. In each round the agent decided from the categorical record whether to keep its current family or move to another chemistry. After the final target had been cleared, the second campaign continued for two more rounds at the top target, and we asked the agent to extend the polyimide search and clear the target with a new candidate (Supporting Information, Section~S2).

Two controls used the same library and MD protocol without the agent (Supporting Information, Section~S4). The random control drew polymers uniformly from the eligible library, and the frozen-family control continued down the GNN ranking of the second campaign's first-round PPTA family. Campaign and control summaries report the mean with the sample standard deviation and the median.

\subsection{Candidate library, search, and the GNN}

We kept the candidate library fixed so that successive family queries searched the same structures. The library was \PIoneM{}, a polymer-informatics database of approximately one million hypothetical polymer repeat units.\cite{ma2020pi1m} The workflow used RDKit\cite{rdkit2026} to canonicalize repeat units encoded with the simplified molecular-input line-entry system (SMILES), remove duplicates, and exclude polymers represented in the thermal-conductivity training set. This left 988,654 repeat units in the search library, of which the 987,084 that the molecular builder can process were eligible for MD. The server returned the eligible matches of each family query, the GNN ranked them, and the agent selected a batch.

We used PolyGraphMT to predict thermal conductivity from each repeat-unit graph.\cite{alosious2026adept} This model predicts several properties at multiple fidelity levels. We used its MD thermal-conductivity output, which was trained on MD values for 2,259 polymers. Its weights stayed fixed in every round of both campaigns and in the frozen-family control.

\subsection{All-atom molecular dynamics simulation protocol}

\begin{figure*}[!t]
    \centering
    \includegraphics[width=0.98\textwidth]{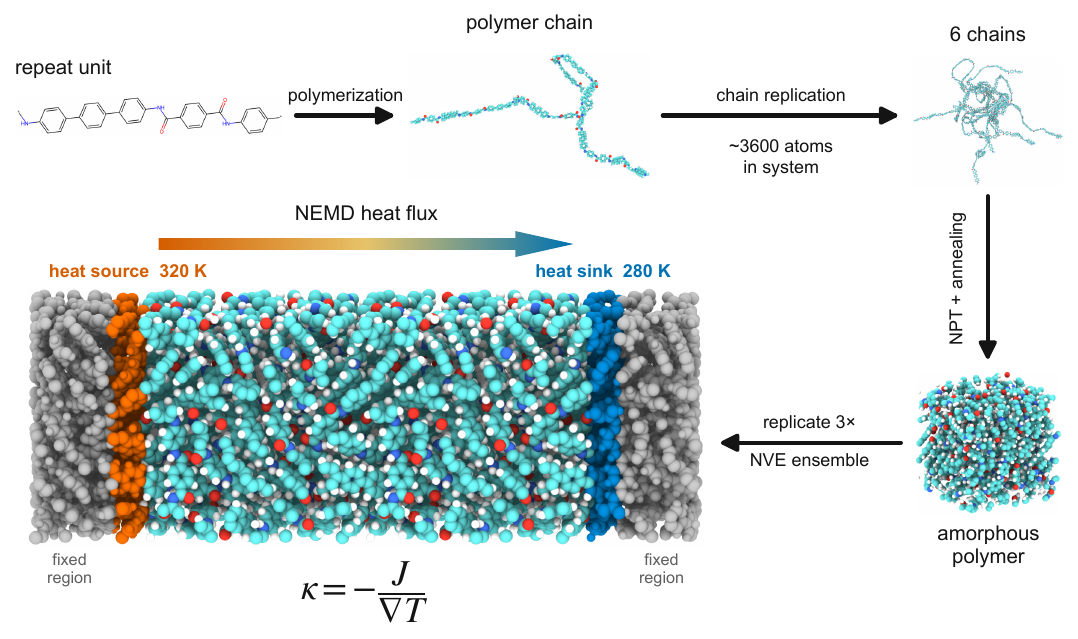}
    \caption{All-atom MD workflow used for every candidate in this work. A \PIoneM{} repeat unit was converted into an approximately 600-atom polymer chain, six copies were packed and equilibrated, and the amorphous cell was replicated threefold along the transport direction. Direct nonequilibrium molecular dynamics (NEMD) used fixed end regions and 320 and 280~K reservoirs to establish the heat flux and temperature gradient used to calculate \kappaTC{}. The repeat unit and atomistic renderings show the cell evaluated during the first campaign for the extended para-aryl aramid selected in Round 3. NPT denotes constant atom number, pressure, and temperature, and NVE denotes constant atom number, volume, and energy.}
    \label{fig:md_protocol}
\end{figure*}

To compare candidates under consistent simulation conditions, ADEPT used the same atom-count target, equilibration schedule, and nonequilibrium molecular dynamics (NEMD) protocol for every candidate (\cref{fig:md_protocol}).

The ADEPT workflow treated the two asterisks in each repeat-unit SMILES, which mark where a repeat unit bonds to the next, as attachment sites and used pysimm to build one methyl-capped chain of approximately 600 atoms by random-walk polymerization.\cite{fortunato2017pysimm} The force field was the second-generation General Amber Force Field (GAFF2)\cite{wang2004gaff,he2020gaff2} with Gasteiger charges.\cite{gasteiger1980charges} After force-field assignment, the chain was energy-minimized, and six randomly rotated and translated copies were placed in a cubic box at an initial density of 0.01~\si{\gram\per\centi\metre\cubed}.

Each cell was equilibrated in the Large-scale Atomic/Molecular Massively Parallel Simulator (LAMMPS)\cite{thompson2022lammps} with the multi-stage ADEPT protocol, an initial relaxation followed by annealing.\cite{alosious2026adept} The initial relaxation, without electrostatics, heated the dilute packing to 1000~K and compressed it to 500~atm. The annealing stage restored electrostatics, cooled the cell to 300~K at 140~\si{\kelvin\per\nano\second}, and equilibrated it for 8~ns at 300~K and 1~atm (Supporting Information, Section~S3).

For thermal conductivity, the equilibrated cell was replicated threefold along the transport direction, and direct NEMD\cite{schelling2002nemd} with Langevin reservoirs at 320 and 280~K ran for 5~ns in the same simulation geometry as our earlier polymer-blend study.\cite{xu2024polymerblend} Thermal conductivity was calculated from the energy exchanged with the reservoirs, the cell cross-section, and the fitted temperature gradient, averaged over the last 4~ns (Supporting Information, Section~S3).

A candidate whose cell did not complete was packed again, up to three attempts, and after a third failure it was recorded as a build failure and counted against the budget. A completed calculation took a median of 29.7~h on 48 CPU cores, about $1.4\times10^3$ core-hours (Supporting Information, Section~S3).

\section{Results and discussion}
\label{sec:results}

\subsection{Categorical MD feedback guided the first campaign to its final target}
\label{sec:results_v3}

\begin{figure*}[!t]
    \centering
    \includegraphics[width=0.90\textwidth]{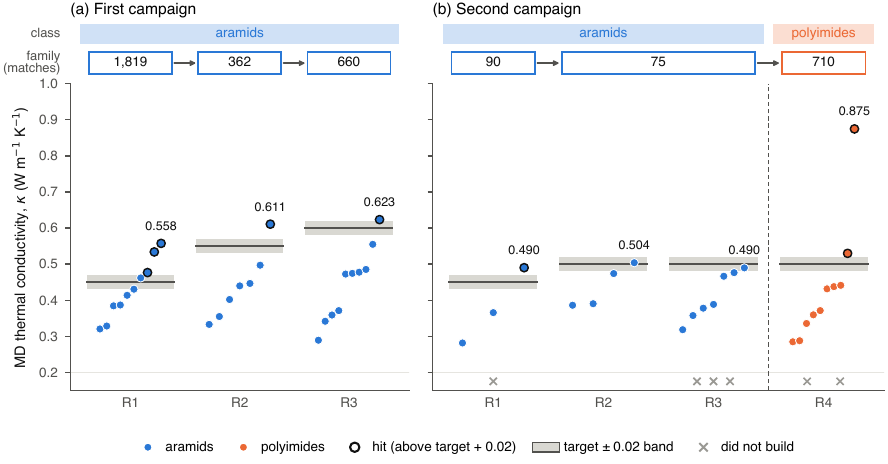}
    \caption{MD thermal conductivity of every candidate evaluated until each campaign cleared its final target, by round. Above each panel, the upper track gives the polymer class and the lower track the family the agent searched in each round, labeled with its number of build-eligible matches (family names in \cref{tab:rounds,tab:rounds_v4}). Arrows mark a new family query. Each point is one candidate, colored by polymer class. Gray bands mark the target the round was judged against, $\pm$0.02~\unitk{}, and outlined points are hits. Crosses at the bottom mark build failures. The number above each round is its highest value. (a) The first campaign searched a different family of aramids in each round. (b) The second campaign searched two families of aramids over three rounds, with Rounds 2 and 3 sharing one family, and then switched to polyimides (dashed line).}
    \label{fig:campaigns}
\end{figure*}

\begin{figure*}[!t]
    \centering
    \includegraphics[width=0.86\textwidth]{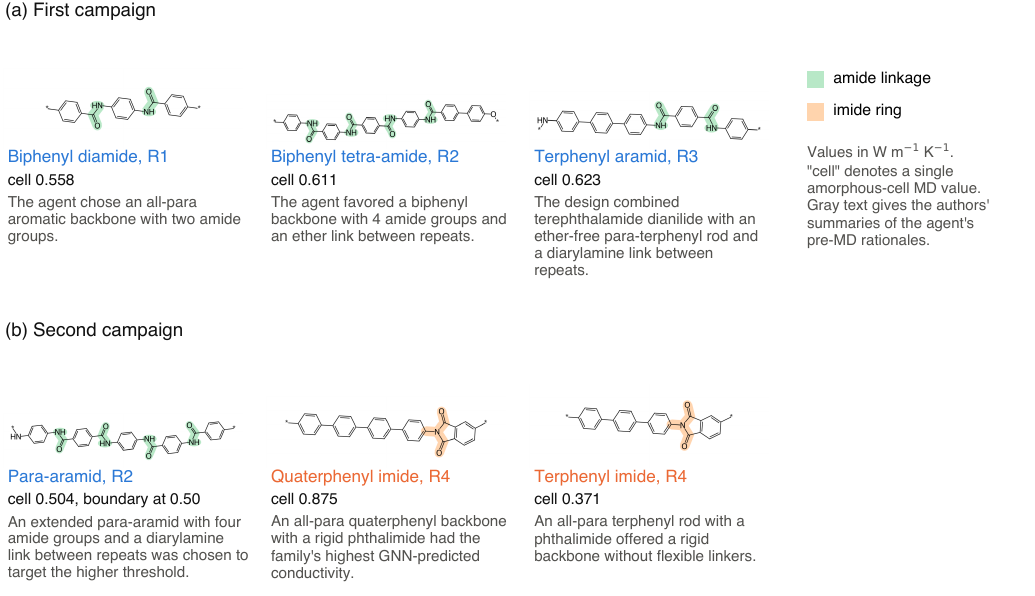}
    \caption{Candidate structures from the two campaigns. Each panel gives the MD value and a summary of the rationale the agent recorded before MD. Green marks amide linkages and orange imide rings, and asterisks are the polymer attachment points. (a) The best candidate of each round of the first campaign. (b) The second campaign's best aramid, the Round 4 quaterphenyl imide that cleared the top target, and the terphenyl imide from the same round, which has one fewer phenylene ring.}
    \label{fig:structures}
\end{figure*}

The first campaign cleared the final 0.60~\unitk{} target after three rounds, using 27 of the 80 MD evaluations allowed over eight rounds (\cref{fig:campaigns}a and \cref{tab:rounds}, with all 27 candidates and their rationales in Supporting Information, Tables~S5 and S6 and Figures~S2 to S4). Each round searched a different family of aramids, and the three families together held 2,444 of the 987,084 build-eligible repeat units (Supporting Information, Fig.~S1).

\begin{table*}[!t]
\centering
\caption{Round sequence of the first campaign. All three families are aramids. Targets and reported \kappaTC{} values are in \unitk{}. Counts report categorical outcomes at the active target.}
\label{tab:rounds}
\small
\begin{tabularx}{\textwidth}{@{}c c >{\raggedright\arraybackslash}p{3.0cm} >{\centering\arraybackslash}p{1.0cm} c >{\centering\arraybackslash}p{1.9cm} >{\centering\arraybackslash}p{1.2cm} >{\centering\arraybackslash}p{1.25cm} X@{}}
\toprule
Round & Class & Family the agent searched (matches) & Target & $n$ & Hit / boundary / negative & Build failures & Highest \kappaTC{} & Next search \\
\midrule
R1 & aramid & Para-aromatic diamides (1,819) & 0.45 & 10 & 3 / 2 / 5 & 0 & 0.558 & Terephthaloyl-centered analogs \\
R2 & aramid & Terephthaloyl-centered aramids (362) & 0.55 & 7 & 1 / 0 / 6 & 0 & 0.611 & Amide and biphenyl variants of the Round 2 hit \\
R3 & aramid & Terephthalamide-dianilide and extended para-aryl rods (660) & 0.60 & 10 & 1 / 0 / 9 & 0 & 0.623 & Campaign complete \\
\bottomrule
\end{tabularx}
\end{table*}

\begin{figure*}[!t]
    \centering
    \includegraphics[width=0.90\textwidth]{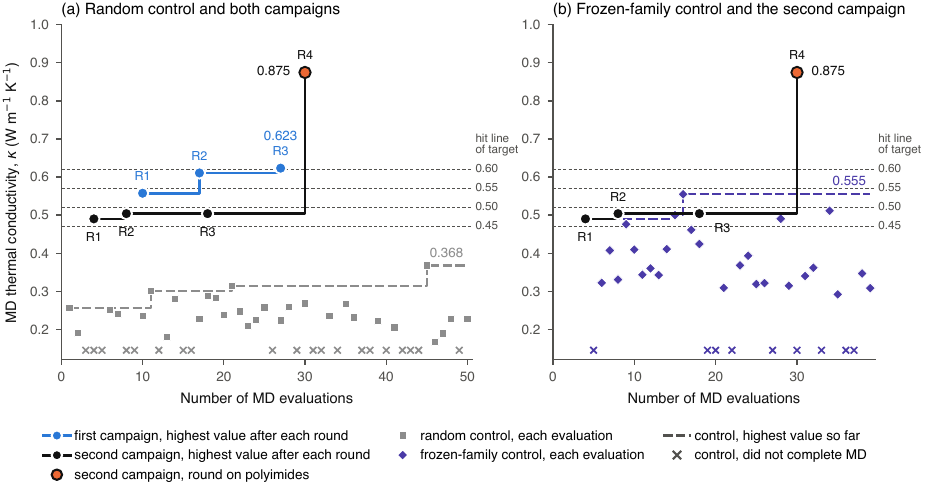}
    \caption{The campaigns compared with searches without an agent, by number of MD evaluations. Solid lines give the highest MD value of each campaign after each round, and dashed lines give the highest value of each control so far. Horizontal dashed lines are the hit lines, 0.02~\unitk{} above each of the four targets, and crosses mark control candidates that did not complete MD. (a) The random control, library polymers in the order they were drawn until 30 had completed MD, with both campaigns. (b) The frozen-family control, which continued the GNN ranking in the first-round PPTA family without the agent, with the second campaign. The control line starts from the Round 1 result. The orange marker is the round on polyimides.}
    \label{fig:controls}
\end{figure*}

\begin{table*}[t]
\centering
\caption{Round sequence of the second campaign. Targets and \kappaTC{} are in \unitk{}. Counts are categorical outcomes at the target the round was judged against, and a hit needs \kappaTC{} above the target plus the 0.02 band. Build failures are listed separately from the outcome counts. Class gives the polymer class of the round's family.}
\label{tab:rounds_v4}
\small
\begin{tabularx}{\textwidth}{@{}c c >{\raggedright\arraybackslash}X >{\centering\arraybackslash}p{1.2cm} c >{\centering\arraybackslash}p{2.6cm} >{\centering\arraybackslash}p{1.6cm} >{\centering\arraybackslash}p{1.8cm}@{}}
\toprule
Round & Class & Family the agent searched (matches) & Target & $n$ & Hit / boundary / negative & Build failures & Highest \kappaTC{} \\
\midrule
R1 & aramid & full PPTA repeat (90) & 0.45 & 4 & 1 / 0 / 2 & 1 & 0.490 \\
R2 & aramid & all-para PPTA rods (75) & 0.50 & 4 & 0 / 1 / 3 & 0 & 0.504 \\
R3 & aramid & all-para PPTA rods (75) & 0.50 & 10 & 0 / 1 / 6 & 3 & 0.490 \\
R4 & polyimide & N-aryl phthalimides (710) & 0.50 & 12 & 2 / 0 / 8 & 2 & 0.875 \\
\bottomrule
\end{tabularx}
\end{table*}

\begin{figure*}[!t]
    \centering
    \includegraphics[width=0.98\textwidth]{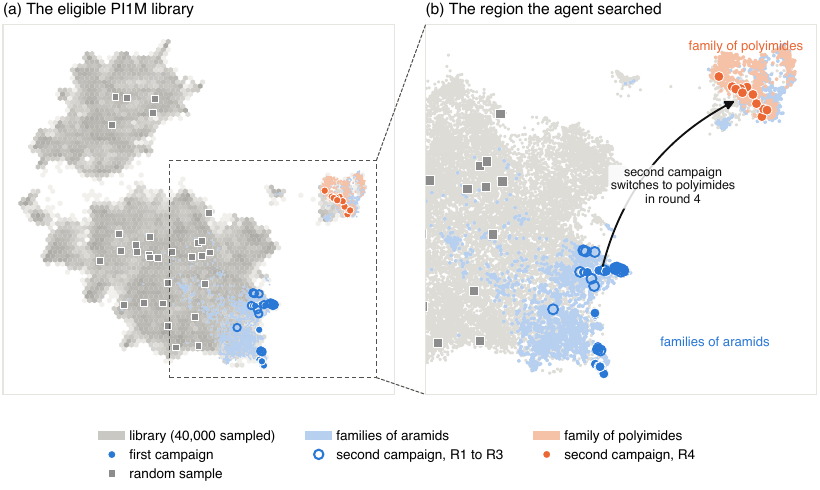}
    \caption{Where the campaigns searched in the \PIoneM{} library. (a) Uniform manifold approximation and projection (UMAP) of extended-connectivity fingerprints (ECFP4) for 40,000 repeat units sampled from the eligible library (gray), with the members of the families the agent defined in both campaigns shaded by polymer class, the 27 first-campaign and 30 second-campaign candidates, and the 30 random polymers. (b) Enlarged view of the boxed region. The arrow marks the second campaign's switch from aramids to polyimides in Round 4. The family of each round and the embedding settings are given in the Supporting Information, Fig.~S1.}
    \label{fig:chemspace}
\end{figure*}

The first query tested the agent's hypothesis that secondary amides would strengthen interchain coupling and para-linked aromatic rings would increase backbone rigidity (\cref{fig:structures}a). Earlier work links both factors to polymer thermal conductivity.\cite{wei2021thermaltransport,hayashi2022radonpy} Round 1 cleared the 0.45 and 0.50~\unitk{} targets, so Round 2 was judged against 0.55~\unitk{}. Eight of the ten Round 1 candidates contained ether or diarylamine linkages, and the two candidates that cleared 0.50~\unitk{} were the two without them. The agent read this pattern from the categorical outcomes, and its next query required a terephthaloyl-centered core.

Over the next two rounds the categorical outcomes moved the agent toward a terephthalamide core on a longer para-linked aromatic backbone (\cref{tab:rounds}). In Round 2 the candidate without ether or diarylamine linkages, to which the agent had given its highest confidence, was negative at 0.446~\unitk{}. The hit, at 0.611~\unitk{}, was a four-amide, biphenyl-containing aramid with one ether linkage. The agent built its Round 3 query on this hit, and a para-terphenyl aramid joined to the next repeat through a diarylamine linkage cleared the final target at 0.623~\unitk{} (\cref{fig:structures}a).

As a random control, we evaluated 30 repeat units drawn uniformly from the library, none of which fell within the three aramid families (Supporting Information, Section~S4, Table~S9, and Fig.~S1). The random polymers had a mean \kappaTC{} of $0.243\pm0.042$~\unitk{} and a highest value of 0.368~\unitk{}, whereas the 27 first-campaign candidates had a mean of $0.438\pm0.089$~\unitk{}. The first campaign reached 0.558~\unitk{} in its first ten evaluations, above the highest random value (\cref{fig:controls}a). Of the 27 first-campaign candidates, 12 were at or above 0.45~\unitk{}, and none of the random polymers was (\cref{fig:campaigns}a).

\subsection{The second campaign switched from aramids to polyimides}
\label{sec:results_v4}

A second, independent run repeated the task with the same four targets, library, and 80-evaluation budget (Supporting Information, Section~S2 and Tables~S7 and S8). The agent again opened with aramids, the chemistry from which the first campaign had started. Its initial query selected the 90-member PPTA family, and a PPTA tetra-amide with a diarylamine link between repeats reached 0.490~\unitk{}, clearing the 0.45 target and falling inside the band around 0.50. Rounds 2 and 3 both searched one 75-member family, in which the agent favored all-para rods in Round 2 and longer, more amide-dense rods in Round 3. Their highest values, 0.504 and 0.490~\unitk{}, stayed below the 0.52~\unitk{} hit line for 0.50 (\cref{fig:campaigns}b and \cref{tab:rounds_v4}).

After reviewing the preceding rounds' outcomes, the agent left aramids for other rigid-rod aromatic polymers and chose N-aryl phthalimides, a family of 710 polyimides. Among the 12 candidates submitted for MD, an all-para quaterphenyl phthalimide reached 0.875~\unitk{} and cleared 0.50, 0.55, and 0.60 in one round (\cref{fig:structures}b).

As a baseline, the frozen-family control continued down the GNN ranking of the first-round PPTA family without the agent until 26 further candidates completed MD (Supporting Information, Section~S4 and Table~S10). Their mean was $0.385\pm0.074$~\unitk{} and their highest value 0.555~\unitk{}, so none exceeded 0.57~\unitk{}, the hit line for 0.55~\unitk{} (\cref{fig:controls}b). By comparison, the agent cleared 0.55 and 0.60~\unitk{} with the quaterphenyl imide in Round 4.

The campaign cleared all four targets after four rounds and 30 evaluations, and 8 of its 24 completed candidates were at or above 0.45~\unitk{} (\cref{fig:campaigns}b). It extended the search from aramid families to a polyimide family, which the first campaign did not query (\cref{fig:chemspace}).

\subsection{The agent's family choices shaped what MD found}
\label{sec:discussion}

The two campaigns followed different search paths. In the first, hits within aramid families led the agent to revise its queries while retaining aromatic amide motifs. In the second, three aramid rounds failed to clear the 0.50~\unitk{} target, after which the agent moved to N-aryl phthalimides. In both campaigns, the GNN and MD protocol remained fixed, while the agent changed the family presented for ranking. A surrogate can prioritize candidates within a family but cannot select candidates excluded by its defining query. In the frozen-family control, continued GNN ranking of the initial PPTA family produced no hit at 0.55 or 0.60~\unitk{} among 26 additional candidates.

The agent made these decisions from categorical MD outcomes and never saw the numerical conductivity values. When choosing the next family, it weighed these outcomes together with the structures it had already evaluated. Each round's family query, selected batch, and accompanying rationales were recorded before MD, preserving what the agent proposed before the corresponding results were known. The resulting record traces how the agent used MD feedback to revise the chemistry families presented to the fixed GNN. Because the library, the ranking model, and the MD workflow are all server tools, the same harness can search another library or run another simulation protocol without changes to the agent.

With each evaluation costing about $1.4\times10^3$ core-hours, the campaigns used one amorphous cell per candidate, so each hit, boundary, or negative label describes one packing of a polymer. Thermal conductivity varies between packings of the same polymer, with standard deviations of 0.08 to 0.30~\unitk{} over 20 cells of each of four campaign polymers (Supporting Information, Section~S5). Among the four, the quaterphenyl imide had the highest 20-cell mean, $0.719\pm0.303$~\unitk{}, followed by the first campaign's top-target aramid at $0.555\pm0.150$~\unitk{}. Each 20-cell mean lay below its campaign value, as expected for candidates selected for their high values. A cleared target therefore records that one cell of a candidate exceeded the hit line, and the mean over many cells estimates the thermal conductivity of the polymer. Comparisons between groups of candidates, such as the means of the 27 first-campaign and 30 random polymers, average over this variation.

\section{Conclusions}
\label{sec:conclusion}

In summary, we developed \polycosci{}, a recurrent agent harness in which an LLM agent chose which chemistry family all-atom MD evaluated next. After each round, the agent learned which of its candidates had cleared the active target. With this feedback the agent cleared four ordered thermal-conductivity targets from 0.45 to 0.60~\unitk{} in two campaigns, using 27 and 30 of the 80 allowed evaluations, with one simulated cell per candidate. In the first campaign, it revised its aramid families after early hits. In the second it left aramids for rigid-rod polyimides after three rounds without a hit at 0.50~\unitk{} and cleared the remaining targets in one round. By comparison, continuing down the GNN ranking of that campaign's first-round PPTA family without the agent produced no hit at 0.55 or 0.60~\unitk{}. These two campaigns suggest that an agent can use categorical MD outcomes to select the chemistry families evaluated by a fixed GNN-MD workflow, a decision previously made by experts. The same harness may be applied to other materials, properties, libraries, and simulation protocols.

\section*{Conflicts of interest}

There are no conflicts to declare.

\section*{Data availability}

The Supporting Information provides the candidate structures and MD outcomes. The code will be released on GitHub.

\section*{AI usage statement}

During the preparation of this work, the authors used Claude Code (Anthropic) with Claude Opus and Fable series models. Claude Code was used to write the harness code and the analysis and figure scripts. It was also used to search the literature and edit the manuscript text under the authors' direction. These uses are separate from the role of Claude Opus 4.8 as the agent in the two campaigns, which the Methods describe. The authors reviewed and edited the output and take full responsibility for the content of this publication.

\section*{Acknowledgements}

We thank the National Science Foundation for its support (Award No. 2332270, 204785, 204388). We thank the Center for Research Computing at the University of Notre Dame for computing resources, on which all MD calculations in this work ran. We also appreciate the support from the Foundation Models and Applications Lab of the DAC Initiative.

\begingroup
\footnotesize
\bibliographystyle{unsrtnat}
\bibliography{references}
\endgroup

\end{document}


\maketitle
\vspace{-2.5em}

\setcounter{section}{0}
\renewcommand{\thesection}{S\arabic{section}}
\renewcommand{\theHsection}{S\arabic{section}}
\setcounter{figure}{0}
\renewcommand{\thefigure}{S\arabic{figure}}
\renewcommand{\theHfigure}{S\arabic{figure}}
\setcounter{table}{0}
\renewcommand{\thetable}{S\arabic{table}}
\renewcommand{\theHtable}{S\arabic{table}}

\section{Campaign workflow}

Before the first round of each campaign we fixed the objective, search library, molecular dynamics (MD) protocol, targets, and simulation budget. During a campaign, the agent chose the family queries and candidate batches and planned later rounds from categorical outcomes without receiving numerical \kappaTC{} values. Both campaigns used the same task and the same server. \cref{tab:authority} lists the division of work, \cref{tab:lineage} the first campaign's family lineage, and \cref{sec:si_v4} the second campaign's queries.

Both campaigns used Claude Opus 4.8 (\texttt{claude-opus-4-8}).

\begin{table}[ht]
\centering
\caption{Components, functions, and inputs in both campaigns.}
\label{tab:authority}
\begin{tabularx}{\textwidth}{@{}l X X@{}}
\toprule
Component & Function & Inputs \\
\midrule
Human & Authorized the property, candidate source, ordered targets, boundary band, MD protocol, and budget before the campaign & Scientific objective and operating constraints \\
Artificial intelligence (AI) agent & Chose chemistry families, authored family queries, called the graph neural network (GNN), selected candidates, and wrote candidate rationales & Round instructions, current target, structures, GNN ranking, family size, and prior categorical outcomes \\
PolyCoSci Model Context Protocol (MCP) server & Resolved searches, checked eligibility, submitted high-performance computing (HPC) jobs, processed results, and assigned outcome categories & Candidate records and MD outputs \\
\bottomrule
\end{tabularx}
\end{table}

\begin{table}[ht]
\centering
\caption{Chemistry-family lineage across the first campaign's three rounds.}
\label{tab:lineage}
\begin{tabularx}{\textwidth}{@{}c X X X@{}}
\toprule
Round & Inputs carried forward & Agent action & MD outcome \\
\midrule
R1 & Ordered targets, build-eligible library, budget, and build constraints & Chose aromatic amides, authored family queries, selected ten candidates, and wrote their rationales & Three categorical hits at the 0.45~\unitk{} target, two of which also cleared 0.50~\unitk{} \\
R2 & Round 1 structures, categorical outcomes, and the agent's post-round interpretation favoring rigid para-aramids & Authored a terephthaloyl-centered query and selected seven new analogs & One hit at 0.55~\unitk{} \\
R3 & Round 1 and Round 2 structures, categorical outcomes, and the agent's post-round interpretation centered on the Round 2 hit & Authored the dual terephthalamide-dianilide plus biphenyl query and selected ten new candidates & One hit at 0.60~\unitk{} \\
\bottomrule
\end{tabularx}
\end{table}

\begin{figure}[!htbp]
    \centering
    \includegraphics[width=0.8\textwidth]{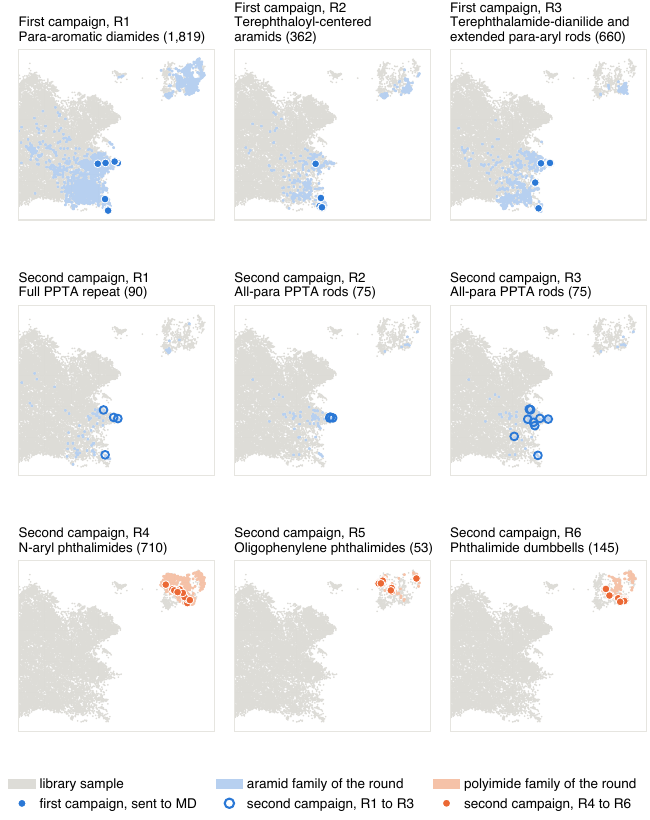}
    \caption{Chemistry families searched in each round, shown on enlarged regions of the main-text chemical-space map. Panels show each family, colored by polymer class (light blue for aramids, light orange for polyimides), and the candidates selected for MD. The first row shows the first campaign's three rounds, and the second and third rows the second campaign's six rounds. Rounds 2 and 3 of the second campaign matched the same 75-member family, and its Round 5 and Round 6 families are subsets of the 710-member Round 4 family. All panels use the same precomputed two-dimensional uniform manifold approximation and projection (UMAP) of extended-connectivity fingerprints with diameter four (ECFP4). The gray background in every panel is the same sample of 40,000 candidates from the 987,084-member build-eligible \PIoneM{} library as in the main-text map. The embedding used 2048-bit ECFP4 fingerprints, the Jaccard metric, 25 neighbors, a minimum distance of 0.25, and pseudorandom seed 20260713. The recorded family queries and buildability filter give 1,819, 362, and 660 matches in the first campaign and 90, 75, 75, 710, 53, and 145 in the second. The random-control candidates fall outside these families.}
    \label{fig:si_chemical_space}
\end{figure}

\FloatBarrier
\section{Second-campaign queries and operation}
\label{sec:si_v4}

The second campaign started as a new run with no access to the first campaign's record. \Cref{tab:si_v4_queries} lists the family query of each round and its match count.

\begin{table}[ht]
\centering
\caption{Family queries of the second campaign. Each SMARTS query is matched against the fixed search library, and counts report build-eligible repeat units.}
\label{tab:si_v4_queries}
\small
\begin{tabularx}{\textwidth}{@{}c >{\raggedright\arraybackslash}X r@{}}
\toprule
Round & Family query (SMARTS) & Matches \\
\midrule
R1 & \path{O=C(c1ccc(cc1)C(=O)Nc1ccc(NC(=O)c2ccc(cc2)C(=O))cc1)} & 90 \\
R2 & \path{O=C(Nc1ccc(N)cc1)c1ccc(cc1)C(=O)Nc1ccc(N)cc1} & 75 \\
R3 & \path{Nc1ccc(cc1)NC(=O)c1ccc(cc1)C(=O)Nc1ccc(cc1)N} & 75 \\
R4 & \path{O=C1N(-c3ccc(-c4ccccc4)cc3)C(=O)c2ccccc21} & 710 \\
R5 & \path{O=C1c2ccccc2C(=O)N1c1ccc(-c2ccc(-c3ccccc3)cc2)cc1} & 53 \\
R6 & \path{O=C1c2ccccc2C(=O)N1c1ccc(-c2ccc(N3C(=O)c4ccccc4C3=O)cc2)cc1} & 145 \\
\bottomrule
\end{tabularx}
\end{table}

Each round of the second campaign was driven by a fresh agent session with instructions summarizing the sealed record. The agent sent four candidates in each of the first two rounds and 10 to 13 new candidates per round afterwards. In Round 3 it also selected two of its Round 1 candidates again, and the server reused their Round 1 results without charging the budget.

No candidate in Rounds 1 to 3 cleared the 0.50~\unitk{} target. In Round 4 the agent reviewed the server's categorical outcomes and decided on its own to leave aramids, first querying polybenzimidazoles and then selecting aromatic polyimides. The fourth round cleared the 0.50, 0.55, and 0.60~\unitk{} targets together. We continued the campaign for two more rounds at the top target, asking the agent to extend the polyimide search and clear the target with a new candidate. Round 5 searched oligophenylene phthalimides, a family of 53, and Round 6 phthalimide dumbbells, a family of 145, both judged against the 0.60~\unitk{} target. Of the 13 Round 5 candidates, 12 completed, with two boundary outcomes, ten negatives, and a highest value of 0.605~\unitk{}. All 12 Round 6 candidates completed, with one hit at 0.920~\unitk{}, one boundary outcome, and ten negatives (\cref{tab:si_v4_candidates}).

\section{Molecular dynamics protocol and analysis}

Equilibration followed the multi-stage ADEPT protocol, an initial relaxation followed by annealing. In the initial relaxation, electrostatic interactions were disabled. The system was first relaxed at 100~K for 2~ps with a 0.1~fs timestep. It was then heated from 100 to 1000~K over 1~ns at constant number, volume, and temperature (NVT). It was next held at 1000~K and 0.1~atm for 50~ps at constant number, pressure, and temperature (NPT). The pressure was then raised from 0.1 to 500~atm over a further 1~ns with a 1~fs timestep. In the annealing stage, electrostatic interactions were restored with a particle-particle particle-mesh solver, with cutoffs of 8~\si{\angstrom} for Lennard-Jones and 12~\si{\angstrom} for real-space electrostatic interactions. In the NPT ensemble, the system was held at 1000~K and 1~atm for 2~ps with a 0.1~fs timestep and cooled to 300~K at 140~\si{\kelvin\per\nano\second}. It was then held at 300~K and 1~atm for 8~ns with a 1~fs timestep. SHAKE constraints were applied in every step that used a 1~fs timestep.

The nonequilibrium molecular dynamics (NEMD) calculation used a 0.25~fs timestep, 12~\si{\angstrom} cutoffs for Lennard-Jones and real-space electrostatic interactions, a constant-number, constant-volume, constant-energy (NVE) interior between the reservoirs, and $2\times10^7$ steps. A candidate's value came from the first packing that completed the thermal-conductivity calculation.

Each 5~ns NEMD trajectory was divided into ten 0.5~ns analysis windows, of which windows 3 to 10 were evaluated. Within each window, the linear temperature-gradient fit used the 1.2~\si{\angstrom} bins of the mobile region between the frozen ends, which the analysis identifies as the bins at or above 250~K because frozen atoms carry no kinetic energy, and it excluded the outermost mobile bin on each side. A window was discarded if the fit failed or produced a non-finite \kappaTC{} value. The run result was the mean across the remaining windows. If none remained, the run produced no result.

Computational cost was taken from 48 completed ADEPT calculations of 34 polymers. Summing the LAMMPS-reported wall times of the two equilibration stages and the thermal-conductivity stage gave a median of 29.7~h with 48 message-passing interface (MPI) processes, each on one CPU core, or about $1.4\times10^3$ core-hours per calculation.

\section{Statistics for the campaigns and controls}
\label{sec:si_stats}

The 27 first-campaign candidates had mean $0.438\pm0.089$~\unitk{}, median 0.440~\unitk{}, and range 0.289 to 0.623~\unitk{}. The 30 random-control polymers had mean $0.243\pm0.042$~\unitk{}, median 0.237~\unitk{}, and range 0.167 to 0.368~\unitk{}. In the random control, a draw that did not complete was replaced by the next draw on the same sealed random stream (seed 20260805). The 30 polymers came from 50 draws.

Through Round 4, the second campaign completed 24 of the 30 candidates charged to its budget, with mean $0.422\pm0.121$~\unitk{}, median 0.389~\unitk{}, range 0.281 to 0.875~\unitk{}, and 8 at or above 0.45~\unitk{}. Its three aramid rounds completed 14 candidates with a maximum of 0.504~\unitk{}. Its polyimide round completed 10, of which 2 exceeded 0.52~\unitk{} and 1 exceeded 0.57 and 0.62~\unitk{}. Over all six rounds it completed 48 of the 55 candidates charged to its budget, with mean $0.413\pm0.144$~\unitk{}, median 0.387~\unitk{}, range 0.224 to 0.920~\unitk{}, and 16 at or above 0.45~\unitk{}. Its three polyimide rounds completed 34, of which 8 exceeded 0.52, 5 exceeded 0.57, and 2 exceeded 0.62~\unitk{}.

The frozen-family control produced 26 completed MD results from 35 candidates. Nine candidates failed three times and were replaced by the next members in GNN order (\cref{tab:si_frozen}). The completed results had mean $0.385\pm0.074$~\unitk{}, median 0.361~\unitk{}, and range 0.292 to 0.555~\unitk{}. One value exceeded 0.52~\unitk{} and none exceeded 0.57~\unitk{}. The control was sized to the 26 candidates the agent selected in the second campaign's second to fourth rounds, of which 21 completed. The agent's fourth round cleared the 0.55 and 0.60~\unitk{} targets, which no control candidate did.

\section{Replication}
\label{sec:si_replication}

Each campaign value came from a single amorphous cell. We evaluated 20 cells of each of four campaign polymers with the campaign MD protocol. The 20 cells were the cell evaluated during the campaign and 19 further cells built and packed anew (\cref{tab:si_replication}). The four polymers are the biphenyl diamide, biphenyl tetra-amide, and terphenyl aramid (IDs 1, 11, and 18 in \cref{tab:candidate_catalogue}) with the highest values in Rounds 1 to 3 of the first campaign, and the quaterphenyl imide (ID 19 in \cref{tab:si_v4_candidates}) that cleared the top target in Round 4 of the second campaign.

Each 20-cell mean lay below its campaign value. The quaterphenyl imide had the highest mean, $0.719\pm0.303$~\unitk{}, and 12 of its 20 cells exceeded 0.62~\unitk{}, the hit line of the top target. The three aramids averaged 0.423 to 0.555~\unitk{}.

\begin{table}[ht]
\centering
\footnotesize
\setlength{\tabcolsep}{5pt}
\caption{The campaign cell and the 20-cell mean of the four polymers, with the sample standard deviation (SD) over the 20 cells. MD values in \unitk{}.}
\label{tab:si_replication}
\begin{tabular}{@{}l cccc@{}}
\toprule
 & Biphenyl diamide & Biphenyl tetra-amide & Terphenyl aramid & Quaterphenyl imide \\
Campaign, round & First, R1 & First, R2 & First, R3 & Second, R4 \\
\midrule
Campaign cell & 0.558 & 0.611 & 0.623 & 0.875 \\
Mean $\pm$ SD & 0.500 $\pm$ 0.142 & 0.423 $\pm$ 0.082 & 0.555 $\pm$ 0.150 & 0.719 $\pm$ 0.303 \\
\bottomrule
\end{tabular}
\end{table}
\clearpage
\section{First-campaign candidates and structures}

\begin{figure}[p]
    \centering
    \includegraphics[page=1,width=0.98\textwidth]{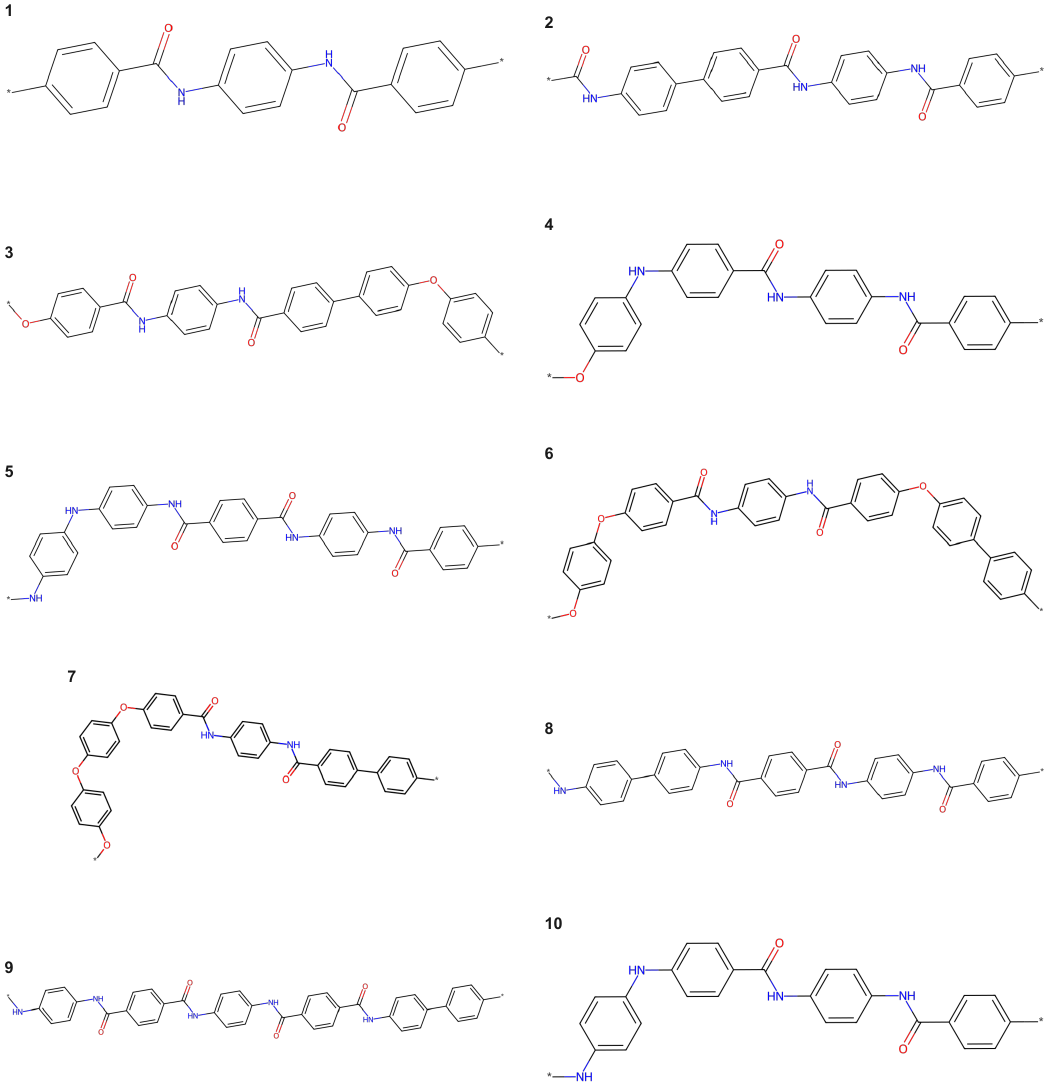}
    \caption{Structures of the ten candidates selected in Round 1. Candidate IDs correspond to \cref{tab:candidate_catalogue}, and asterisks mark polymer attachment points.}
    \label{fig:candidate_structures_r1}
\end{figure}

The catalog below lists the 27 candidates evaluated during the first campaign, and its IDs label the structures in \cref{fig:candidate_structures_r1,fig:candidate_structures_r2,fig:candidate_structures_r3}.

\begingroup
\footnotesize
\setlength{\tabcolsep}{2pt}
\renewcommand{\arraystretch}{1.14}
\begin{longtable}{@{}c c >{\raggedright\arraybackslash}p{10.1cm} c c l@{}}
\caption{All candidates of the first campaign. \kappaTC{} is the single-cell MD value in \unitk{}. The ID labels the structures in \cref{fig:candidate_structures_r1,fig:candidate_structures_r2,fig:candidate_structures_r3}. Outcomes are judged at the round target with the 0.02~\unitk{} band.}\label{tab:candidate_catalogue}\\
\toprule
Round & ID & Repeat unit (SMILES) & \kappaTC{} & Target & Outcome \\
\midrule
\endfirsthead
\multicolumn{6}{l}{\tablename\ \thetable\ continued}\\
\toprule
Round & ID & Repeat unit (SMILES) & \kappaTC{} & Target & Outcome \\
\midrule
\endhead
\midrule
\multicolumn{6}{r}{Continued on next page}\\
\endfoot
\bottomrule
\endlastfoot
R1 & 1 & \nolinkurl{*c1ccc(C(=O)Nc2ccc(NC(=O)c3ccc(*)cc3)cc2)cc1} & 0.558 & 0.45 & hit \\
R1 & 2 & \nolinkurl{*C(=O)Nc1ccc(-c2ccc(C(=O)Nc3ccc(NC(=O)c4ccc(*)cc4)cc3)cc2)cc1} & 0.534 & 0.45 & hit \\
R1 & 3 & \nolinkurl{*Oc1ccc(C(=O)Nc2ccc(NC(=O)c3ccc(-c4ccc(Oc5ccc(*)cc5)cc4)cc3)cc2)cc1} & 0.477 & 0.45 & hit \\
R1 & 4 & \nolinkurl{*Oc1ccc(Nc2ccc(C(=O)Nc3ccc(NC(=O)c4ccc(*)cc4)cc3)cc2)cc1} & 0.462 & 0.45 & boundary \\
R1 & 5 & \nolinkurl{*Nc1ccc(Nc2ccc(NC(=O)c3ccc(C(=O)Nc4ccc(NC(=O)c5ccc(*)cc5)cc4)cc3)cc2)cc1} & 0.431 & 0.45 & boundary \\
R1 & 6 & \nolinkurl{*Oc1ccc(Oc2ccc(C(=O)Nc3ccc(NC(=O)c4ccc(Oc5ccc(-c6ccc(*)cc6)cc5)cc4)cc3)cc2)cc1} & 0.414 & 0.45 & negative \\
R1 & 7 & \nolinkurl{*Oc1ccc(Oc2ccc(Oc3ccc(C(=O)Nc4ccc(NC(=O)c5ccc(-c6ccc(*)cc6)cc5)cc4)cc3)cc2)cc1} & 0.387 & 0.45 & negative \\
R1 & 8 & \nolinkurl{*Nc1ccc(-c2ccc(NC(=O)c3ccc(C(=O)Nc4ccc(NC(=O)c5ccc(*)cc5)cc4)cc3)cc2)cc1} & 0.384 & 0.45 & negative \\
R1 & 9 & \nolinkurl{*Nc1ccc(NC(=O)c2ccc(C(=O)Nc3ccc(NC(=O)c4ccc(C(=O)Nc5ccc(-c6ccc(*)cc6)cc5)cc4)cc3)cc2)cc1} & 0.328 & 0.45 & negative \\
R1 & 10 & \nolinkurl{*Nc1ccc(Nc2ccc(C(=O)Nc3ccc(NC(=O)c4ccc(*)cc4)cc3)cc2)cc1} & 0.320 & 0.45 & negative \\
R2 & 11 & \nolinkurl{*Oc1ccc(-c2ccc(C(=O)Nc3ccc(NC(=O)c4ccc(C(=O)Nc5ccc(C(=O)Nc6ccc(*)cc6)cc5)cc4)cc3)cc2)cc1} & 0.611 & 0.55 & hit \\
R2 & 12 & \nolinkurl{*Oc1ccc(Nc2ccc(NC(=O)c3ccc(C(=O)Nc4ccc(NC(=O)c5ccc(*)cc5)cc4)cc3)cc2)cc1} & 0.497 & 0.55 & negative \\
R2 & 13 & \nolinkurl{*c1ccc(NC(=O)c2ccc(C(=O)Nc3ccc(NC(=O)c4ccc(*)cc4)cc3)cc2)cc1} & 0.446 & 0.55 & negative \\
R2 & 14 & \nolinkurl{*Oc1ccc(C(=O)Nc2ccc(NC(=O)c3ccc(C(=O)Nc4ccc(-c5ccc(*)cc5)cc4)cc3)cc2)cc1} & 0.440 & 0.55 & negative \\
R2 & 15 & \nolinkurl{*Oc1ccc(C(=O)Nc2ccc(NC(=O)c3ccc(C(=O)Nc4ccc(C(=O)Nc5ccc(-c6ccc(*)cc6)cc5)cc4)cc3)cc2)cc1} & 0.402 & 0.55 & negative \\
R2 & 16 & \nolinkurl{*Oc1ccc(Oc2ccc(Oc3ccc(C(=O)Nc4ccc(NC(=O)c5ccc(C(=O)Nc6ccc(*)cc6)cc5)cc4)cc3)cc2)cc1} & 0.355 & 0.55 & negative \\
R2 & 17 & \nolinkurl{*Oc1ccc(NC(=O)c2ccc(C(=O)Nc3ccc(NC(=O)c4ccc(-c5ccc(*)cc5)cc4)cc3)cc2)cc1} & 0.333 & 0.55 & negative \\
R3 & 18 & \nolinkurl{*Nc1ccc(-c2ccc(-c3ccc(NC(=O)c4ccc(C(=O)Nc5ccc(*)cc5)cc4)cc3)cc2)cc1} & 0.623 & 0.60 & hit \\
R3 & 19 & \nolinkurl{*Nc1ccc(-c2ccc(NC(=O)c3ccc(C(=O)Nc4ccc(Oc5ccc(-c6ccc(-c7ccc(*)cc7)cc6)cc5)cc4)cc3)cc2)cc1} & 0.555 & 0.60 & negative \\
R3 & 20 & \nolinkurl{*Nc1ccc(NC(=O)c2ccc(NC(=O)c3ccc(C(=O)Nc4ccc(-c5ccc(-c6ccc(*)cc6)cc5)cc4)cc3)cc2)cc1} & 0.485 & 0.60 & negative \\
R3 & 21 & \nolinkurl{*Oc1ccc(Oc2ccc(-c3ccc(Oc4ccc(Oc5ccc(NC(=O)c6ccc(C(=O)Nc7ccc(*)cc7)cc6)cc5)cc4)cc3)cc2)cc1} & 0.478 & 0.60 & negative \\
R3 & 22 & \nolinkurl{*Nc1ccc(-c2ccc(-c3ccc(NC(=O)c4ccc(NC(=O)c5ccc(C(=O)Nc6ccc(*)cc6)cc5)cc4)cc3)cc2)cc1} & 0.474 & 0.60 & negative \\
R3 & 23 & \nolinkurl{*Nc1ccc(-c2ccc(-c3ccc(NC(=O)c4ccc(C(=O)Nc5ccc(*)cc5)cc4)cc3)cc2C)cc1} & 0.472 & 0.60 & negative \\
R3 & 24 & \nolinkurl{*Nc1ccc(-c2ccc(-c3ccc(NC(=O)c4ccc(C(=O)Nc5ccc(C(=O)Nc6ccc(*)cc6)cc5)cc4)cc3)cc2)cc1} & 0.371 & 0.60 & negative \\
R3 & 25 & \nolinkurl{*Nc1ccc(-c2ccc(-c3ccc(Nc4ccc(NC(=O)c5ccc(C(=O)Nc6ccc(*)cc6)cc5)cc4)cc3)cc2)cc1} & 0.359 & 0.60 & negative \\
R3 & 26 & \nolinkurl{*Nc1ccc(Oc2ccc(-c3ccc(-c4ccc(NC(=O)c5ccc(C(=O)Nc6ccc(*)cc6)cc5)cc4)cc3)cc2)cc1} & 0.342 & 0.60 & negative \\
R3 & 27 & \nolinkurl{*Nc1ccc(Nc2ccc(NC(=O)c3ccc(C(=O)Nc4ccc(-c5ccc(*)cc5)cc4)cc3)cc2)cc1} & 0.289 & 0.60 & negative \\
\end{longtable}
\endgroup

\begingroup
\footnotesize
\setlength{\tabcolsep}{3pt}
\renewcommand{\arraystretch}{1.12}
\begin{longtable}{@{}c c c >{\raggedright\arraybackslash}p{14.6cm}@{}}
\caption{The agent's pre-MD rationales for the 27 first-campaign candidates. The text retains the agent's chemical hypotheses and confidence judgments from the records. Candidate IDs match \cref{tab:candidate_catalogue}. Values in \unitk{}.}\label{tab:rationales}\\
\toprule
Round & ID & \kappaTC{} & Rationale (author paraphrase) \\
\midrule
\endfirsthead
\multicolumn{4}{l}{\tablename\ \thetable\ continued}\\
\toprule
Round & ID & \kappaTC{} & Rationale (author paraphrase) \\
\midrule
\endhead
\bottomrule
\endfoot
R1 & 1 & 0.558 & Two amide groups on a para-linked aromatic backbone whose end rings join into a biphenyl between repeats. The agent expected high conductivity from its all-para backbone and dense amide hydrogen bonding. \\
R1 & 2 & 0.534 & Biphenyl aramid with three amides, selected for the expected combination of a stiff all-para backbone and interchain coupling through amide hydrogen bonds. \\
R1 & 3 & 0.477 & Aryl-ether-biphenyl aramid. The agent expected the biphenyl and para-amide backbone to provide rigidity, ether spacers to support ordered packing, and amide hydrogen bonds to strengthen interchain thermal coupling. \\
R1 & 4 & 0.462 & Aramid with a para-amide core, an ether link between repeats, and an in-chain diarylamine. The agent expected the aromatic backbone to provide rigidity, the ether and amine groups to affect packing, and the amides to strengthen interchain thermal coupling. \\
R1 & 5 & 0.431 & Terephthalamide bridging para-phenylenediamines, with three amides and two diarylamine links per repeat. The agent expected high conductivity from the para-linked backbone and a bidirectional amide hydrogen-bond network. \\
R1 & 6 & 0.414 & Poly(aryl ether amide) with an in-chain biphenyl. The agent expected the aromatic backbone and amide hydrogen bonds to support heat transport, with ether flexibility aiding processability. \\
R1 & 7 & 0.387 & Aramid with a para-amide core, poly(aryl ether) spacers, and an in-chain biphenyl. The agent expected the ethers to aid ordered packing, the amides to couple chains, and the biphenyl group to add rigidity. \\
R1 & 8 & 0.384 & Biphenyl-linked terephthalamide with three amides and one diarylamine link. The agent expected para-biphenyl conjugation to increase chain stiffness and persistence length, while the amide core supplied interchain hydrogen bonding for heat transport. \\
R1 & 9 & 0.328 & Long tetra-amide aramid with an in-chain biphenyl and a diarylamine link between repeats. The agent expected its amide density and all-para backbone to favor interchain coupling and heat transport. \\
R1 & 10 & 0.320 & The agent expected the diarylamine and para-aminobenzamide backbone to combine rigid para-phenylene segments with interchain hydrogen bonding through secondary amides. \\
R2 & 11 & 0.611 & Backbone with biphenyl, four amides, and an ether link between repeats. The agent viewed it as a close analog of candidate 15, of which it is a positional isomer, and assigned high confidence to this structural choice. \\
R2 & 12 & 0.497 & Terephthaloyl-diamide core resembling the earlier hits, with an ether link between repeats and a secondary aryl-amine linker. The agent associated both linkers with negative Round 1 outcomes and selected the candidate on GNN rank despite low confidence in its structural features. \\
R2 & 13 & 0.446 & All-para aramid with three amides, whose end rings join into a biphenyl between repeats, and no ether or amine backbone linker. The agent associated these features with the Round 1 hits (candidates 1 and 2), which cleared 0.50~\unitk{}, and gave this candidate its highest structural confidence for clearing the 0.55~\unitk{} target. \\
R2 & 14 & 0.440 & Backbone with three amides, biphenyl, and an ether link between repeats. The agent associated the biphenyl group with the favorable outcome of candidate 2 and assigned moderate-to-high confidence. \\
R2 & 15 & 0.402 & Backbone with four amides, biphenyl, and an ether link between repeats. The agent expected dense hydrogen bonding and backbone rigidity, regarding biphenyl as a favorable feature of candidate 2. Its confidence was high, second to candidate 13. \\
R2 & 16 & 0.355 & Ether-rich aramid with three ether linkers and a dense amide core, compared by the agent with the Round 1 negative candidate 7. This was its lowest-confidence candidate. It expected a negative MD outcome and retained the GNN-ranked candidate to test the effect of ether density at the 0.55~\unitk{} target. \\
R2 & 17 & 0.333 & Biphenyl-containing aramid with three amides and an ether link between repeats. The agent viewed it as a close analog of candidate 14 with the amide and ether positions exchanged, and assigned moderate confidence. \\
R3 & 18 & 0.623 & Terephthalamide dianilide on an ether-free p-terphenyl rod, with a diarylamine link between repeats. The agent viewed it as a rigid analog of candidate 11 with additional biphenyl stacking. \\
R3 & 19 & 0.555 & Terephthalamide dianilide on terphenyl and biphenyl segments, with one aryl-ether spacer and a diarylamine link between repeats. The agent expected greater flexibility than candidate 11 and attributed the high GNN prediction to the amide density and extended rigid backbone. \\
R3 & 20 & 0.485 & Tri-amide aramid on an ether-free, all-para p-terphenyl rod, selected as an analog of candidate 11. \\
R3 & 21 & 0.478 & Terephthalamide dianilide on a biphenyl rod with multiple aryl-ether linkers. The agent considered the ethers unfavorable and attributed its top-10 GNN rank to the amide groups and rigid backbone. \\
R3 & 22 & 0.474 & Tri-amide terephthaloyl on an ether-free, all-para p-terphenyl rod. The agent emphasized its three aromatic amides. \\
R3 & 23 & 0.472 & Ether-free p-terphenyl aramid with one methyl substituent and a terephthalamide-dianilide core, selected as a close analog of another p-terphenyl analog of candidate 11 in the same batch. \\
R3 & 24 & 0.371 & Ether-free terphenyl rod with a terephthalamide group and an additional aryl amide. The agent expected this amide pattern to improve on candidate 11. \\
R3 & 25 & 0.359 & Terephthalamide-dianilide core on an ether-free, all-para p-terphenyl/diarylamine rod. The agent expected greater stiffness than candidate 11's biphenyl backbone and judged this its best analog for exceeding 0.60~\unitk{}. \\
R3 & 26 & 0.342 & Terphenyl-rod terephthalamide dianilide with one aryl-ether spacer. The agent expected greater flexibility than candidate 11 and attributed the high predicted conductivity to the amide density and backbone length. \\
R3 & 27 & 0.289 & Terephthalamide dianilide with two diarylamine links on a biphenyl rod, selected as an all-para, ether-free analog of candidate 11. \\
\end{longtable}
\endgroup

\begin{figure}[p]
    \centering
    \includegraphics[page=2,width=0.98\textwidth]{figures/fig_candidate_structures.pdf}
    \caption{Structures of the seven candidates selected in Round 2. Candidate IDs correspond to \cref{tab:candidate_catalogue}, and asterisks mark polymer attachment points.}
    \label{fig:candidate_structures_r2}
\end{figure}

\begin{figure}[p]
    \centering
    \includegraphics[page=3,width=0.98\textwidth]{figures/fig_candidate_structures.pdf}
    \caption{Structures of the ten candidates selected in Round 3. Candidate IDs correspond to \cref{tab:candidate_catalogue}, and asterisks mark polymer attachment points.}
    \label{fig:candidate_structures_r3}
\end{figure}

\FloatBarrier

\section{Second-campaign candidates}

\begingroup\footnotesize
\begin{longtable}{@{}c c >{\raggedright\arraybackslash}p{10.2cm} r r l@{}}
\caption{All candidates of the second campaign. \kappaTC{} is the single-cell MD value in \unitk{}. Outcomes are judged at the round target with the 0.02~\unitk{} band.}\label{tab:si_v4_candidates}\\
\toprule
Round & ID & Repeat unit (SMILES) & \kappaTC{} & Target & Outcome \\
\midrule
\endfirsthead
\multicolumn{6}{l}{\tablename\ \thetable\ continued}\\
\toprule
Round & ID & Repeat unit (SMILES) & \kappaTC{} & Target & Outcome \\
\midrule
\endhead
\midrule
\multicolumn{6}{r}{Continued on next page}\\
\endfoot
\bottomrule
\endlastfoot
R1 & 1 & \path{*Nc1ccc(NC(=O)c2ccc(C(=O)Nc3ccc(NC(=O)c4ccc(C(=O)Nc5ccc(*)cc5)cc4)cc3)cc2)cc1} & 0.490 & 0.45 & hit \\
R1 & 2 & \path{*Oc1ccc(NC(=O)c2ccc(C(=O)Nc3ccc(NC(=O)c4ccc(C(=O)Nc5ccc(*)cc5)cc4)cc3)cc2)cc1} & 0.366 & 0.45 & negative \\
R1 & 3 & \path{*Nc1ccc(NC(=O)c2ccc(C(=O)Nc3ccc(NC(=O)c4ccc(C(=O)Nc5ccc(-c6ccc(*)cc6)cc5)cc4)cc3)cc2)cc1} & 0.281 & 0.45 & negative \\
R1 & 4 & \path{*Nc1ccc(-c2ccc(NC(=O)c3ccc(C(=O)Nc4ccc(NC(=O)c5ccc(C(*)=O)cc5)cc4)cc3)cc2)cc1} &  & 0.45 & did not build \\
R2 & 5 & \path{*Nc1ccc(NC(=O)c2ccc(C(=O)Nc3ccc(NC(=O)c4ccc(NC(=O)c5ccc(*)cc5)cc4)cc3)cc2)cc1} & 0.504 & 0.50 & boundary \\
R2 & 6 & \path{*Nc1ccc(NC(=O)c2ccc(C(=O)Nc3ccc(Nc4ccc(*)cc4)cc3)cc2)cc1} & 0.474 & 0.50 & negative \\
R2 & 7 & \path{*Nc1ccc(NC(=O)c2ccc(C(=O)Nc3ccc(NC(=O)c4ccc(*)cc4)cc3)cc2)cc1} & 0.390 & 0.50 & negative \\
R2 & 8 & \path{*Nc1ccc(Nc2ccc(NC(=O)c3ccc(C(=O)Nc4ccc(NC(=O)c5ccc(*)cc5)cc4)cc3)cc2)cc1} & 0.386 & 0.50 & negative \\
R3 & 9 & \path{*Oc1ccc(C(=O)Nc2ccc(NC(=O)c3ccc(C(=O)Nc4ccc(NC(=O)c5ccc(*)cc5)cc4)cc3)cc2)cc1} & 0.490 & 0.50 & boundary \\
R3 & 10 & \path{*Nc1ccc(NC(=O)c2ccc(C(=O)Nc3ccc(NC(=O)c4ccc(C(=O)c5ccc(*)cc5)cc4)cc3)cc2)cc1} & 0.476 & 0.50 & negative \\
R3 & 11 & \path{*Nc1ccc(NC(=O)c2ccc(C(=O)Nc3ccc(NC(=O)c4ccc(*)cc4)c(CC)c3)cc2)cc1} & 0.466 & 0.50 & negative \\
R3 & 12 & \path{*Oc1ccc(NC(=O)c2ccc(C(=O)Nc3ccc(NC(=O)c4ccc(C(=O)Nc5ccc(NC(*)=O)cc5)cc4)cc3)cc2)cc1} & 0.388 & 0.50 & negative \\
R3 & 13 & \path{*C(=O)Nc1ccc(NC(=O)c2ccc(C(=O)Nc3ccc(NC(=O)c4ccc(*)cc4)cc3)cc2)cc1} & 0.378 & 0.50 & negative \\
R3 & 14 & \path{*Nc1ccc(NC(=O)c2ccc(C(=O)Nc3ccc(NC(=O)c4ccc(*)c(C)c4)cc3C)cc2)cc1} & 0.357 & 0.50 & negative \\
R3 & 15 & \path{*Nc1ccc(NC(=O)c2ccc(C(=O)Nc3ccc(NC(=O)c4ccc(*)cc4)cc3)c(C)c2)cc1C} & 0.318 & 0.50 & negative \\
R3 & 16 & \path{*Nc1ccc(NC(=O)c2ccc(C(=O)Nc3ccc(NC(*)=O)cc3)cc2)cc1} &  & 0.50 & did not build \\
R3 & 17 & \path{*Nc1ccc(NC(=O)c2ccc(C(=O)Nc3ccc(NC(=O)c4ccc(C(=O)Nc5ccc(C(*)=O)cc5)cc4)cc3)cc2)cc1} &  & 0.50 & did not build \\
R3 & 18 & \path{*Nc1ccc(NC(=O)c2ccc(C(=O)Nc3ccc(NC(=O)c4ccc(C(*)=O)cc4)cc3)cc2)cc1} &  & 0.50 & did not build \\
R4 & 19 & \path{*c1ccc(-c2ccc(-c3ccc(-c4ccc(N5C(=O)c6ccc(*)cc6C5=O)cc4)cc3)cc2)cc1} & 0.875 & 0.50 & hit \\
R4 & 20 & \path{*c1ccc(Nc2ccc(-c3ccc(N4C(=O)c5ccc(*)cc5C4=O)cc3)cc2)cc1} & 0.530 & 0.50 & hit \\
R4 & 21 & \path{*c1ccc(Oc2ccc(-c3ccc(-c4ccc(N5C(=O)c6ccc(-c7ccc8c(c7)C(=O)N(*)C8=O)cc6C5=O)cc4)cc3)cc2)cc1} & 0.441 & 0.50 & negative \\
R4 & 22 & \path{*C(=O)Nc1ccc(-c2ccc(-c3ccc(N4C(=O)c5ccc(*)cc5C4=O)cc3)cc2)cc1} & 0.438 & 0.50 & negative \\
R4 & 23 & \path{*c1ccc(Oc2ccc(-c3ccc(N4C(=O)c5ccc(*)cc5C4=O)cc3)cc2)cc1} & 0.431 & 0.50 & negative \\
R4 & 24 & \path{*c1ccc(-c2ccc(-c3ccc(N4C(=O)c5ccc(*)cc5C4=O)cc3)cc2)cc1} & 0.371 & 0.50 & negative \\
R4 & 25 & \path{*C(=O)Nc1ccc(Oc2ccc(-c3ccc(N4C(=O)c5ccc(*)cc5C4=O)cc3)cc2)cc1} & 0.359 & 0.50 & negative \\
R4 & 26 & \path{*c1ccc2c(c1)C(=O)N(c1ccc(-c3ccc(Oc4ccc(-c5ccc(Oc6ccc(-n7c(=O)c8cc(*)ccc8c8ccccc87)cc6)cc5)cc4)cc3)cc1)C2=O} & 0.335 & 0.50 & negative \\
R4 & 27 & \path{*C(=O)c1ccc(-c2ccc(-c3ccc(N4C(=O)c5ccc(*)cc5C4=O)cc3)cc2)cc1} & 0.288 & 0.50 & negative \\
R4 & 28 & \path{*c1ccc(NC(=O)c2ccc(C(=O)Nc3ccc(-c4ccc(N5C(=O)c6ccc(*)cc6C5=O)cc4)cc3)cc2)cc1} & 0.285 & 0.50 & negative \\
R4 & 29 & \path{*c1ccc(/C(C)=N/c2ccc(-c3ccc(-c4ccc(N5C(=O)c6ccc(*)cc6C5=O)cc4)cc3)cc2)cc1} &  & 0.50 & did not build \\
R4 & 30 & \path{*Oc1ccc(Oc2ccc(-c3ccc(Oc4ccc(NC(=O)c5ccc6c(c5)C(=O)N(c5ccc(-c7ccc(N8C(=O)c9ccc(*)cc9C8=O)cc7)cc5)C6=O)cc4)cc3)cc2)cc1} &  & 0.50 & did not build \\
R5 & 31 & \path{*Cc1ccc2c(c1)C(=O)N(c1ccc(-c3ccc(-c4ccc(-c5ccc(N6C(=O)c7ccc(*)cc7C6=O)cc5)cc4)cc3)cc1)C2=O} & 0.605 & 0.60 & boundary \\
R5 & 32 & \path{*c1ccc(-c2ccc(-c3ccc(N4C(=O)c5ccc(*)cc5C4=O)cc3C=O)cc2)cc1} & 0.586 & 0.60 & boundary \\
R5 & 33 & \path{*c1ccc(-c2ccc(-c3ccc(N4C(=O)c5ccc(-c6ccc7c(c6)C(=O)N(*)C7=O)cc5C4=O)cc3)c(C(F)(F)F)c2)cc1} & 0.556 & 0.60 & negative \\
R5 & 34 & \path{*c1ccc(-c2ccc(-c3ccc(N4C(=O)c5ccc(Oc6ccc7c(c6)C(=O)N(*)C7=O)cc5C4=O)cc3)cc2)cc1} & 0.524 & 0.60 & negative \\
R5 & 35 & \path{*c1ccc(-c2ccc(-c3ccc(-c4ccc(N5C(=O)c6ccc(Oc7ccc8c(c7)C(=O)N(*)C8=O)cc6C5=O)cc4)cc3)cc2)cc1} & 0.372 & 0.60 & negative \\
R5 & 36 & \path{*c1ccc(-c2ccc(-c3ccc(N4C(=O)c5ccc(-c6cccc7c6C(=O)N(*)C7=O)cc5C4=O)cc3)cc2)cc1} & 0.346 & 0.60 & negative \\
R5 & 37 & \path{*c1ccc2c(c1)C(=O)N(c1ccc(-c3ccc(-c4ccc(N5C(=O)c6ccc(*)cc6C5=O)cc4)cc3)cc1)C2=O} & 0.305 & 0.60 & negative \\
R5 & 38 & \path{*c1ccc(-c2ccc(-c3ccc(N4C(=O)c5ccc(-c6ccc7c(c6)C(=O)N(*)C7=O)cc5C4=O)cc3-c3ccccc3)cc2)cc1OC} & 0.299 & 0.60 & negative \\
R5 & 39 & \path{*c1ccc(-c2ccc(-c3ccc(N4C(=O)c5ccc(-c6ccc7c(c6)C(=O)N(*)C7=O)cc5C4=O)cc3)cc2C(F)(F)F)cc1} & 0.245 & 0.60 & negative \\
R5 & 40 & \path{*c1ccc(-c2ccc(-c3ccc(N4C(=O)c5ccc(-c6ccc7c(c6)C(=O)N(*)C7=O)cc5C4=O)cc3)cc2)c(C(F)(F)F)c1} & 0.240 & 0.60 & negative \\
R5 & 41 & \path{*c1ccc(-c2ccc(-c3ccc(N4C(=O)c5ccc(Sc6ccc7c(c6)C(=O)N(*)C7=O)cc5C4=O)cc3)cc2)cc1} & 0.237 & 0.60 & negative \\
R5 & 42 & \path{*c1ccc(-c2ccc(-c3ccc(N4C(=O)c5ccc(C(*)(C(F)(F)F)C(F)(F)F)cc5C4=O)cc3)cc2)cc1} & 0.224 & 0.60 & negative \\
R5 & 43 & \path{*/N=N/c1ccc(-c2ccc(-c3ccc(N4C(=O)c5ccc(*)cc5C4=O)cc3)cc2)cc1} &  & 0.60 & did not build \\
R6 & 44 & \path{*C(=O)Oc1ccc(-c2ccc(OC(=O)c3ccc4c(c3)C(=O)N(c3ccc(-c5ccc(N6C(=O)c7ccc(*)cc7C6=O)cc5)cc3)C4=O)cc2)cc1} & 0.920 & 0.60 & hit \\
R6 & 45 & \path{*C(=O)Nc1ccc(NC(=O)c2ccc3c(c2)C(=O)N(c2ccc(-c4ccc(N5C(=O)c6ccc(*)cc6C5=O)cc4)cc2)C3=O)nc1} & 0.585 & 0.60 & boundary \\
R6 & 46 & \path{*C(=O)Nc1ccc(NC(=O)c2ccc(Oc3ccc4c(c3)C(=O)N(c3ccc(-c5ccc(N6C(=O)c7ccc(*)cc7C6=O)cc5)cc3)C4=O)cc2)cc1} & 0.479 & 0.60 & negative \\
R6 & 47 & \path{*c1ccc2c(c1)C(=O)N(c1ccc(-c3ccc(N4C(=O)c5ccc(*)cc5C4=O)cc3)cc1)C2=O} & 0.476 & 0.60 & negative \\
R6 & 48 & \path{*c1ccc(C(=O)Nc2ccc(NC(=O)c3ccc4c(c3)C(=O)N(c3ccc(-c5ccc(N6C(=O)c7ccc(*)cc7C6=O)cc5)cc3)C4=O)cc2)cc1} & 0.448 & 0.60 & negative \\
R6 & 49 & \path{*C(=O)Nc1ccc(C(=O)c2ccc(NC(=O)c3ccc4c(c3)C(=O)N(c3ccc(-c5ccc(N6C(=O)c7ccc(*)cc7C6=O)cc5)cc3)C4=O)cc2)cc1} & 0.442 & 0.60 & negative \\
R6 & 50 & \path{*C(=O)Nc1ccc(NC(=O)c2ccc3c(c2)C(=O)N(c2ccc(-c4ccc(N5C(=O)c6ccc(*)cc6C5=O)cc4)cc2)C3=O)cc1} & 0.394 & 0.60 & negative \\
R6 & 51 & \path{*C(=O)Nc1ccc(-c2ccc(NC(=O)c3ccc4c(c3)C(=O)N(c3ccc(-c5ccc(N6C(=O)c7ccc(*)cc7C6=O)cc5)cc3)C4=O)cc2)cc1} & 0.362 & 0.60 & negative \\
R6 & 52 & \path{*C(=O)Nc1ccc2c(c1)C(=O)N(c1ccc(-c3ccc(N4C(=O)c5ccc(*)cc5C4=O)cc3)cc1)C2=O} & 0.281 & 0.60 & negative \\
R6 & 53 & \path{*C(=O)Nc1ccc(NC(=O)c2ccc3c(c2)C(=O)N(c2ccc(-c4ccc(N5C(=O)c6ccc(*)cc6C5=O)cc4)c(C)c2)C3=O)cc1} & 0.277 & 0.60 & negative \\
R6 & 54 & \path{*C(=O)Nc1ccc(Sc2ccc(NC(=O)c3ccc4c(c3)C(=O)N(c3ccc(-c5ccc(N6C(=O)c7ccc(*)cc7C6=O)cc5)cc3)C4=O)cc2)cc1} & 0.275 & 0.60 & negative \\
R6 & 55 & \path{*C(=O)Oc1ccc(OC(=O)c2ccc3c(c2)C(=O)N(c2ccc(-c4ccc(N5C(=O)c6ccc(*)cc6C5=O)cc4)cc2)C3=O)cc1} & 0.246 & 0.60 & negative \\
\end{longtable}
\endgroup

\begingroup
\footnotesize
\setlength{\tabcolsep}{3pt}
\renewcommand{\arraystretch}{1.12}
\begin{longtable}{@{}c c c >{\raggedright\arraybackslash}p{14.6cm}@{}}
\caption{The agent's pre-MD rationales for the 55 second-campaign candidates. The text retains the agent's chemical hypotheses and confidence judgments from the records. A blank value marks a build failure. Candidate IDs match \cref{tab:si_v4_candidates}. Values in \unitk{}.}\label{tab:si_v4_rationales}\\
\toprule
Round & ID & \kappaTC{} & Rationale (author paraphrase) \\
\midrule
\endfirsthead
\multicolumn{4}{l}{\tablename\ \thetable\ continued}\\
\toprule
Round & ID & \kappaTC{} & Rationale (author paraphrase) \\
\midrule
\endhead
\bottomrule
\endfoot
R1 & 1 & 0.490 & PPTA tetra-amide with a diarylamine link between repeats and fully para, linear geometry, ranked third by the GNN within the family. The agent chose it as the reference high-conductivity aramid, combining a rigid rod with strong amide hydrogen bonding. \\
R1 & 2 & 0.366 & Para-aramid tetra-amide with the same backbone as candidate 1 and an oxy-aniline terminus, ranked fourth by the GNN. The agent included this minor polar variation of the rigid hydrogen-bonded core to test how sensitive conductivity is to the chain terminus. \\
R1 & 3 & 0.281 & Fully para-linked PPTA backbone with four amide linkages, an in-chain biphenyl, and a diarylamine link between repeats, ranked first by the GNN. The agent expected maximal backbone rigidity and dense interchain hydrogen bonding to give low phonon scattering, the mechanism it associated with Kevlar-type aramids. \\
R1 & 4 &  & Triple para-aramid segment extended by a biphenyl diamine, ranked second by the GNN. The agent expected the extra biphenyl unit to stiffen the backbone while keeping the ladder of amide hydrogen bonds, raising conductivity by reducing conformational disorder. \\
R2 & 5 & 0.504 & Extended para-aramid with four all-para amide linkages and a diarylamine link between repeats. The agent expected a longer rigid-rod segment and a higher density of hydrogen bonds per unit length than in the Round 1 hit (candidate 1), aimed at the next target, and excluded biphenyl and ether motifs. \\
R2 & 6 & 0.474 & Rigid all-para rod with one terephthalamide and two diarylamine links between p-phenylene rings, ranked first by the GNN. The agent expected the fully para backbone to maximize chain linearity and interchain amide hydrogen bonding for heat transport along the chain, extending the pure-PPTA Round 1 hit toward the next target. \\
R2 & 7 & 0.390 & Para tri-amide of terephthalamide and p-phenylenediamine units with a diarylamine link between repeats, the most PPTA-like rigid rod in the batch, with dense amide hydrogen bonding and no flexible or twisting linkages. The agent judged it the strongest pick on mechanistic grounds for exceeding 0.52~\unitk{}, the hit line for the 0.50~\unitk{} target. \\
R2 & 8 & 0.386 & Pure para-linked aramid rod with p-phenylenediamine spacers. The agent expected the all-para geometry to keep the backbone extended and rigid, and it deliberately avoided the biphenyl twist and the ether hinge of the Round 1 candidates that failed to build or gave negative outcomes. \\
R3 & 9 & 0.490 & All-para tetra-amide with an aryl ether at the chain end, which the agent considered benign. It saw the candidate as a near-pure rigid rod that complemented its series of chain lengths. \\
R3 & 10 & 0.476 & All-para aramid chain with a rigid aromatic benzophenone (ketone) bridge and a diarylamine link between repeats, which the agent treated as a separate high-conductivity direction. It tested whether a fully aromatic rigid linker without an amide outperforms pure amide rods. \\
R3 & 11 & 0.466 & All-para tri-amide with one ethyl substituent and a diarylamine link between repeats, a side-chain-length variant that tested how sensitive conductivity is to packing. \\
R3 & 12 & 0.388 & Long all-para tetra-amide backbone whose repeats join through a carbamate link. The agent read the oxygen at the end of the repeat unit as a benign aryl ether and added the candidate for chain-length coverage as a near-pure PPTA rod. \\
R3 & 13 & 0.378 & Pure all-para tetra-amide with diacyl termini, a clean rigid rod that the GNN ranked highly. The agent used it to test an alternative registry of hydrogen bonds against the band around the 0.50~\unitk{} target. \\
R3 & 14 & 0.357 & All-para tri-amide with two methyl substituents in an alternative pattern and a diarylamine link between repeats, a packing and steric variant within the rigid-rod family. \\
R3 & 15 & 0.318 & All-para tri-amide with two methyl ring substituents and a diarylamine link between repeats. The agent tested whether modest methyl side groups shift chain packing and conductivity without breaking backbone rigidity. \\
R3 & 16 &  & All-para di-amide whose repeats join through a urea link, the short end of the agent's series relating chain length to conductivity. \\
R3 & 17 &  & Longest pure all-para PPTA chain in the screened family, with five amides per repeat. The agent extended the trend toward longer all-para rods that it drew from the Round 2 boundary candidate 5, aiming to exceed 0.52~\unitk{} with maximal amide hydrogen-bond density and no flexible linkages. \\
R3 & 18 &  & Pure all-para tetra-amide with symmetric diacyl termini, a close rigid-rod analog of the Round 2 boundary candidate 5 with high amide hydrogen-bond density and no kinks. \\
R4 & 19 & 0.875 & All-para quaterphenyl backbone terminated by a rigid phthalimide, with the highest GNN prediction in the family. The agent expected maximal rod-like stiffness, full biphenyl conjugation, and strong dipolar coupling between imide groups on neighboring chains. \\
R4 & 20 & 0.530 & Biphenyl diamine bridged to a phthalimide through a secondary aryl amine linker. The agent expected the NH group to add hydrogen-bonded interchain coupling to a rigid aromatic backbone. \\
R4 & 21 & 0.441 & Bis-imide polyimide with a terphenyl core, a directly bonded bi-phthalimide, and one aryl ether link. The agent aimed to maximize the density of imide dipoles for interchain phonon coupling. \\
R4 & 22 & 0.438 & Terphenyl phthalimide rigid rod carrying an amide group, which pairs the rigid polyimide backbone with aramid-style interchain hydrogen-bond donors and acceptors. \\
R4 & 23 & 0.431 & Biphenyl phthalimide rigid core with one ether swivel added for processability. The agent expected it to keep a high aromatic content and interchain coupling through the imide groups. \\
R4 & 24 & 0.371 & All-para terphenyl rigid-rod backbone with a phthalimide and no flexible linker. The agent expected high stiffness and conjugation together with strong interchain interactions between imide groups. \\
R4 & 25 & 0.359 & Biphenyl phthalimide rod with an amide and one ether swivel, combining a rigid backbone, interchain hydrogen bonds, and moderate processability. \\
R4 & 26 & 0.335 & Highly aromatic polymer that pairs biphenyl segments and a phthalimide with a phenanthridinone, a fused lactam that the agent read as a naphthalimide-like imide. The agent expected its dense imide dipoles to give strong interchain phonon coupling despite two ether swivels. \\
R4 & 27 & 0.288 & Terphenyl phthalimide rigid rod capped by an aromatic ketone. The agent expected sustained conjugation and rigidity with strong interchain coupling through the imide and carbonyl groups. \\
R4 & 28 & 0.285 & Hybrid that joins a para-terephthalamide aramid segment to a biphenyl phthalimide rod, combining the hydrogen-bonding motif of aramids with a rigid polyimide backbone. \\
R4 & 29 &  & Terphenyl phthalimide rod extended by a fourth phenylene through an azomethine (imine) linkage that preserves conjugation, with a high aromatic fraction and interchain imide dipoles. \\
R4 & 30 &  & Highly aromatic bis-imide polyimide with biphenyl cores. The agent expected its dense imide dipoles to support interchain phonon transport and its ether links to aid chain packing. \\
R5 & 31 & 0.605 & Bis-phthalimide bridged by an all-para quaterphenyl of four conjugated phenylenes, which extends the rigid-rod backbone of the Round 4 hit (candidate 19) into a symmetric bis-imide. It was the longest purely conjugated rod in the batch, with a terminal CH$_2$ at one attachment point, and the agent's main candidate for exceeding 0.62~\unitk{}. \\
R5 & 32 & 0.586 & Pure all-para terphenyl N-phthalimide with a single pendant aldehyde. The agent viewed it as a close analog of its best candidate so far, with a minimal electron-withdrawing substituent. \\
R5 & 33 & 0.556 & Terphenyl bridging a directly bonded bi-phthalimide with a pendant CF$_3$ group off the backbone. The agent chose it for its very high aromatic density, planarity, and rigidity, and for its high GNN rank. \\
R5 & 34 & 0.524 & Terphenyl bis-phthalimide with one ether at the junction between the imides. The agent paired it with the quaterphenyl analog (candidate 35) to separate the effect of rod length from that of a single ether linkage. \\
R5 & 35 & 0.372 & All-para quaterphenyl rod of the Round 4 hit (candidate 19), terminated in a bis-phthalimide with one ether at the junction between the imides. The agent used this longest rod to test whether a single ether is tolerable when the conjugated four-ring core dominates. \\
R5 & 36 & 0.346 & Terphenyl bridging two directly bonded phthalimides, which the agent read as a phthalimide and a fused naphthalimide, maximally planar and rigid. The agent used it to probe how conjugation length and fused rings affect conductivity. \\
R5 & 37 & 0.305 & Terphenyl of three all-para phenylenes bridging two phthalimides, fully aromatic with no flexible junction even at the polymer attachment point. The agent considered it the purest rigid-rod analog of its best terphenyl and quaterphenyl candidates. \\
R5 & 38 & 0.299 & Terphenyl bis-phthalimide with a pendant phenyl and a methoxy group. The agent tested whether the bulk of an ortho aryl group and electron donation shift conductivity away from the pure-rod baseline. \\
R5 & 39 & 0.245 & Terphenyl and directly bonded bi-phthalimide with a pendant CF$_3$ on the middle phenylene. \\
R5 & 40 & 0.240 & Terphenyl and bi-phthalimide with the CF$_3$ group on the terminal phenylene, a regiochemical variant of this rigid scaffold. \\
R5 & 41 & 0.237 & Terphenyl bis-phthalimide bridged by a polarizable thioether in place of an ether. The agent tested whether this heavier, more polarizable junction conducts heat better than the ether linkages that had given negative outcomes. \\
R5 & 42 & 0.224 & Pure all-para terphenyl on the imide nitrogen side with a hexafluoroisopropylidene group confined to the junction between repeats. The agent tested a rigid terphenyl backbone paired with the classic 6F linkage. \\
R5 & 43 &  & All-para terphenyl N-phthalimide extended by a rigid, conjugated azo linker (N=N). The agent tested a planar conjugated linker without carbon, distinct from the Round 4 imine (candidate 29) that had failed to build. \\
R6 & 44 & 0.920 & Rigid phthalimide-biphenyl-phthalimide core extended by an all-para biphenyl diester, with a high GNN prediction. The agent expected the ester junctions to conjugate with the aromatic rings and the added biphenyl to lengthen the rigid rod. \\
R6 & 45 & 0.585 & Rigid phthalimide-biphenyl-phthalimide dumbbell terminated by a pyridine diamide that keeps the unit planar and rigid. The agent used this heteroaromatic variant to test whether a ring nitrogen raises conductivity without adding a flexible joint. \\
R6 & 46 & 0.479 & Rigid dumbbell core with two amides and one ether at the terminus, keeping the all-para conjugated backbone. It was the agent's lowest-priority pick, kept to bound the penalty of one flexible ether joint against the strong rigid core. \\
R6 & 47 & 0.476 & Fully aromatic all-para phthalimide-biphenyl-phthalimide dumbbell with the polymer junction placed directly on the benzo ring of the phthalimide, the purest rigid rod in the batch. The agent expected the absence of flexible joints to maximize backbone stiffness and phonon transport and saw it as a stiffer analog of candidate 31, which had cleared 0.55~\unitk{} and fallen within the band of the 0.60~\unitk{} target. It was the agent's top pick for exceeding 0.62~\unitk{}. \\
R6 & 48 & 0.448 & Rigid dumbbell core with a para aryl diamide terminus and all ring linkages para, planar and conjugated, with no flexible joint other than its two amides and a high predicted conductivity. \\
R6 & 49 & 0.442 & Rigid dumbbell core with an aryl ketone and two amides at the terminus, whose carbonyl junctions are conjugated sp$^2$ centers that the agent judged less floppy than an ether. It probed a benzophenone-type junction at a high predicted conductivity. \\
R6 & 50 & 0.394 & Rigid all-para phthalimide-biphenyl-phthalimide core with a para-phenylene diamide junction, giving minimal flexibility and a long conjugation length. \\
R6 & 51 & 0.362 & Rigid phthalimide-biphenyl-phthalimide core extended by an all-para biphenyl diamide terminus, a conjugated aramid-style junction with a high GNN prediction within the rigid family. The agent noted that aramids had been its second-best direction. \\
R6 & 52 & 0.281 & Rigid all-para phthalimide-biphenyl-phthalimide dumbbell with the topology of candidate 31 and one aromatic amide junction. The agent expected the conjugation-preserving amide to keep near-maximal rigidity compared with the directly linked rod (candidate 47) and rated it a strong second pick. \\
R6 & 53 & 0.277 & Rigid dumbbell core with a diamide junction and an ortho methyl on one linker ring, a steric packing variant that the agent likened to candidate 31, whose CH$_2$ link it read as a methyl group. It keeps the all-para conjugated backbone. \\
R6 & 54 & 0.275 & Rigid dumbbell core with a thioether and two amides at the terminus. The agent counted the thioether as a borderline flexible joint and included the candidate, which the GNN ranked high, as a lower-priority probe of the penalty from a sulfur linkage against the rigid core. \\
R6 & 55 & 0.246 & Rigid dumbbell core with a para phenyl diester terminus, a conjugated ester junction, and preserved all-para geometry, which the agent added as an ester-junction data point at a high predicted conductivity. \\
\end{longtable}
\endgroup

\section{Control candidates}

\begingroup\footnotesize
\begin{longtable}{@{}>{\raggedright\arraybackslash}p{12.8cm} r@{}}
\caption{The random control. Thirty repeat units drawn uniformly from the build-eligible library (seed 20260805). MD values in \unitk{}.}\label{tab:si_random}\\
\toprule
Repeat unit (SMILES) & MD \\
\midrule
\endfirsthead
\multicolumn{2}{l}{\tablename\ \thetable\ continued}\\
\toprule
Repeat unit (SMILES) & MD \\
\midrule
\endhead
\midrule
\multicolumn{2}{r}{Continued on next page}\\
\endfoot
\bottomrule
\endlastfoot
\path{*NC(=O)c1ccc(C(=O)NNC(=O)CCCCC(=O)NNC(=O)c2ccc(NC(*)=O)cc2)cc1} & 0.368 \\
\path{*CCCCCCC(C)CCCC(=O)N*} & 0.314 \\
\path{*NC(=O)CCCCCCCNC(=O)CCCCC(*)=O} & 0.301 \\
\path{*CCCCCCCCCCCCOC(=O)NCc1ccc(NC(=O)OCCOc2ccc(C(=O)O*)cc2)cc1} & 0.288 \\
\path{*CC(*)C(=O)NCCN(C)C} & 0.282 \\
\path{*OCCOC(=O)CCCCCCCCCCC(=O)OCCCCCOC(=O)c1ccc(C(=O)OC2CCC(O*)CC2)cc1} & 0.280 \\
\path{*C(=O)NCCCCCCCNC(=O)c1ccc(NC(=O)CCCCc2ccc(*)nc2)cc1} & 0.268 \\
\path{*Oc1ccc(OC(=O)c2cc(OCCCCCCCC)cc(C(*)=O)c2)cc1C(=O)OCCOCC} & 0.268 \\
\path{*CCCCOCCOc1ccc(Oc2ccc(O*)c(OC)c2)cc1OC} & 0.258 \\
\path{*CCCCCCSCCSC(=O)Nc1ccc(NC(=O)CCCCCCCO*)cc1} & 0.257 \\
\path{*CCN(CCOC(=O)c1ccc(C(=O)N*)cc1)c1ccc(OC)c(OC)c1} & 0.256 \\
\path{*Oc1ccc(NC(=O)c2cc(NC(=O)CCCCC(*)=O)ccc2C)cc1} & 0.250 \\
\path{*CCCCCCOc1ccc(/C=C/NC(=O)c2ccc(O*)cc2)cc1} & 0.247 \\
\path{*OC(=O)c1cccc(C(=O)OCCCCCCOC(=O)CCCCCCCCC(*)=O)c1} & 0.240 \\
\path{*CC(=O)Cc1ccc(O*)cc1[N+](=O)[O-]} & 0.238 \\
\path{*CCCCC1CCCN1*} & 0.235 \\
\path{*CCNC(=O)c1ccc(S(=O)(=O)c2ccc(NC(=O)CCCCCCCCCCCCCSC(=O)N3CCC(=O)N(*)C3=O)cc2)cc1} & 0.235 \\
\path{*c1ccc(CC(=O)NCCN(CC)c2ccc(CN(*)c3ccccc3)cc2)cc1} & 0.231 \\
\path{*CCN(CCNC(=O)c1ccc(C(=O)Nc2cccc(N*)n2)cc1)c1ccccc1} & 0.228 \\
\path{*Oc1ccc(C(c2ccccc2)c2ccc(Oc3ccc(C(*)=O)cc3)cc2)cc1Br} & 0.227 \\
\path{*Oc1ccc(C(C)(CC)c2ccc(OC(=O)c3ccc(Sc4ccc(C(*)=O)cc4)cc3)cc2)cc1C(C)(C)C} & 0.227 \\
\path{*CC(O)COc1ccc(S(=O)(=O)c2ccc(OC(=O)CSCCCCC(C)CCC(=O)Oc3ccc(C(=O)Oc4ccc(O*)c(Br)c4)cc3)cc2)cc1} & 0.224 \\
\path{*C(=O)NCc1ccc(NC(=O)c2ccc(*)o2)o1} & 0.223 \\
\path{*Oc1cc(OCCCCCCCCCCOC(=O)Cc2ccc(OC)c(*)c2)ccc1-c1ccc(OC)cc1} & 0.221 \\
\path{*CC(O)COC(=O)C(C)COC(=O)c1ccc(C(=O)OCCCCCC(=O)O*)cc1} & 0.208 \\
\path{*CC(CCCCc1ccccc1)COC(=O)c1ccc(C(*)=O)cc1} & 0.205 \\
\path{*CC(COC(=O)NCCSC(=O)O*)c1ccc([N+](=O)[O-])cc1} & 0.190 \\
\path{*/C=C/C1COC(*)C(OC)C(OC(C)=O)C1(C)C} & 0.189 \\
\path{*CC(*)CC(COc1ccc([N+](=O)[O-])cc1)C(=O)Oc1ccccc1} & 0.179 \\
\path{*OC(C)C(=O)OCC(*)c1ccc(Cl)cc1} & 0.167 \\
\end{longtable}
\endgroup

\begingroup\footnotesize
\begin{longtable}{@{}>{\raggedright\arraybackslash}p{10.6cm} r r l@{}}
\caption{The frozen-family control. Build failures were replaced by the next members in GNN order, which the Status column labels as replacements. Values in \unitk{}.}\label{tab:si_frozen}\\
\toprule
Repeat unit (SMILES) & GNN & MD & Status \\
\midrule
\endfirsthead
\multicolumn{4}{l}{\tablename\ \thetable\ continued}\\
\toprule
Repeat unit (SMILES) & GNN & MD & Status \\
\midrule
\endhead
\midrule
\multicolumn{4}{r}{Continued on next page}\\
\endfoot
\bottomrule
\endlastfoot
\path{*Nc1ccc(-c2ccc(NC(=O)c3ccc(C(=O)Nc4ccc(NC(=O)c5ccc(C(*)=O)cc5)cc4)cc3)cc2)cc1N} & 0.433 &  & did not build \\
\path{*Nc1ccc(Nc2ccc(NC(=O)c3ccc(C(=O)Nc4ccc(NC(=O)c5ccc(C(=O)Nc6ccc(*)cc6)cc5)c(C)c4)cc3C)cc2)cc1} & 0.411 & 0.322 &  \\
\path{*C(=O)Oc1ccc(NC(=O)c2ccc(C(=O)Nc3ccc(NC(=O)c4ccc(C(=O)Nc5ccc(*)cc5)cc4)cc3)cc2)cc1} & 0.398 & 0.407 &  \\
\path{*Nc1ccc(Sc2ccc(NC(=O)c3ccc(C(=O)Nc4ccc(NC(=O)c5ccc(C(=O)Nc6ccc(*)cc6)cc5)cc4)cc3)cc2)cc1} & 0.398 & 0.331 &  \\
\path{*Oc1ccc(OC(=O)c2ccc(C(=O)Nc3ccc(NC(=O)c4ccc(C(=O)Nc5ccc(NC(=O)c6ccc(*)cc6)cc5)cc4)cc3)cc2)cc1} & 0.397 & 0.476 &  \\
\path{*Oc1ccc(NC(=O)c2ccc(C(=O)Nc3ccc(NC(=O)c4ccc(C(=O)Oc5ccc(C(=O)Nc6ccc(*)cc6)cc5)cc4)cc3)cc2)cc1} & 0.397 & 0.409 &  \\
\path{*Oc1ccc(NC(=O)c2ccc(C(=O)Nc3ccc(NC(=O)c4ccc(C(=O)Oc5ccc(*)cc5)cc4)cc3)cc2)cc1} & 0.392 & 0.343 &  \\
\path{*C(=O)c1ccc(C(=O)Nc2ccc(NC(=O)c3ccc(C(=O)Nc4ccc(Sc5ccc(NC(=O)Oc6ccc(*)cc6)cc5)cc4)cc3)cc2)cc1} & 0.385 & 0.360 &  \\
\path{*Nc1ccc(NC(=O)c2ccc(C(=O)Nc3ccc(NC(=O)c4ccc(C(=O)Nc5ccc(*)cc5)c(CSC)c4)cc3)cc2)cc1} & 0.380 & 0.343 &  \\
\path{*Oc1ccc(NC(=O)c2ccc(C(=O)Nc3ccc(NC(=O)c4ccc(C(=O)c5ccc(NC(=O)c6ccc(*)cc6)cc5)cc4)cc3)cc2)cc1} & 0.370 & 0.411 &  \\
\path{*Oc1ccc(NC(=O)c2ccc(C(=O)Nc3ccc(NC(=O)c4ccc(C(=O)Nc5ccc(C(=O)c6ccc(*)cc6)cc5)cc4)cc3)cc2)cc1} & 0.370 & 0.500 &  \\
\path{*Oc1ccc(NC(=O)c2ccc(C(=O)Nc3ccc(NC(=O)c4ccc(C(*)=O)cc4)cc3)cc2)cc1} & 0.368 & 0.555 &  \\
\path{*OC(=O)c1ccc(C(=O)Nc2ccc(NC(=O)c3ccc(C(=O)Nc4ccc(*)cc4)cc3)cc2)cc1} & 0.364 & 0.461 &  \\
\path{*c1ccc(C(=O)Nc2ccc(NC(=O)c3ccc(C(=O)Nc4ccc(NC(=O)c5ccc6c(c5)C(=O)N(*)C6=O)cc4)cc3)cc2)cc1} & 0.361 & 0.424 &  \\
\path{*Nc1ccc(NC(=O)c2ccc(C(=O)c3ccc(C(=O)Nc4ccc(NC(=O)c5ccc(C(*)=O)cc5)cc4)cc3)cc2)cc1} & 0.361 &  & did not build \\
\path{*Nc1ccc(Sc2ccc(NC(=O)c3ccc(C(=O)Nc4ccc(NC(=O)c5ccc(C(*)=O)cc5)cc4)cc3)cc2)c(C)c1} & 0.355 &  & did not build \\
\path{*c1ccc(NC(=O)c2ccc(C(=O)Nc3ccc(NC(=O)c4ccc5c(c4)C(=O)N(*)C5=O)cc3)cc2)cc1} & 0.350 & 0.309 &  \\
\path{*Oc1ccc(NC(=O)c2ccc(C(=O)Nc3ccc(NC(=O)c4ccc(C(=O)Oc5ccc(C(C)(C)c6ccc(Oc7ccc(*)cc7)cc6)cc5)cc4)cc3)cc2)cc1} & 0.350 &  & did not build \\
\path{*Oc1ccc(NC(=O)c2ccc(C(=O)Nc3ccc(NC(=O)c4ccc(C(=O)Nc5ccc(*)cc5)c(C)c4)cc3C)cc2)cc1} & 0.348 & 0.368 &  \\
\path{*Oc1ccc(NC(=O)c2ccc(C(=O)Nc3ccc(NC(=O)c4ccc(C(=O)Nc5ccc(*)cc5)cc4)cc3)cc2)cc1C(=O)O} & 0.346 & 0.393 &  \\
\path{*Sc1ccc(NC(=O)c2ccc(C(=O)Nc3ccc(NC(=O)c4ccc(C(*)=O)cc4)cc3)cc2)cc1} & 0.343 & 0.319 &  \\
\path{*Oc1ccc(NC(=O)c2ccc(NC(=O)c3ccc(C(=O)Nc4ccc(NC(=O)c5ccc(C(*)=O)cc5)cc4)cc3)cc2)cc1OC} & 0.343 & 0.321 &  \\
\path{*Nc1cccc(NC(=O)c2ccc(C(=O)Nc3ccc(NC(=O)c4ccc(C(*)=O)cc4)cc3)cc2)c1} & 0.340 &  & did not build \\
\path{*Sc1cccc(NC(=O)c2ccc(C(=O)Nc3ccc(NC(=O)c4ccc(C(=O)Nc5ccc(*)cc5)cc4)cc3)cc2)c1} & 0.337 & 0.490 &  \\
\path{*CC(=O)Nc1ccc(Oc2ccc(OC(=O)c3ccc(C(=O)Nc4ccc(NC(=O)c5ccc6c(c5)C(=O)N(*)C6=O)cc4)cc3)cc2)cc1} & 0.336 & 0.314 &  \\
\path{*NNC(=O)c1ccc(C(=O)Nc2ccc(NC(=O)c3ccc(C(*)=O)cc3)cc2)cc1} & 0.335 &  & did not build \\
\path{*Oc1ccc(C(=O)c2ccc(C(=O)Nc3ccc(NC(=O)c4ccc(C(=O)c5ccc(C(=O)Nc6ccc(*)cc6)cc5)cc4)cc3)cc2)cc1} & 0.332 & 0.340 & replacement \\
\path{*Oc1ccc(NC(=O)c2ccc(C(=O)Nc3ccc(NC(=O)c4ccc(C(=O)c5ccc(C(=O)c6ccc(*)cc6)cc5)cc4)cc3)cc2)cc1} & 0.332 & 0.362 & replacement \\
\path{*Oc1ccc(C(=O)c2ccc(C(=O)Nc3ccc(NC(=O)c4ccc(C(=O)/N=C/c5ccc(*)cc5)cc4)cc3)cc2)cc1} & 0.327 &  & did not build, replacement \\
\path{*Oc1ccc(NC(=O)c2ccc(C(=O)Nc3ccc(NC(=O)c4ccc(C(*)=O)cc4)cc3)cc2)c(F)c1F} & 0.326 & 0.511 & replacement \\
\path{*C(=O)c1ccc(C(=O)Nc2ccc(NC(=O)c3ccc(C(=O)Nc4cc(*)cc(C(F)(F)F)c4)cc3)cc2)cc1} & 0.324 & 0.292 & replacement \\
\path{*Nc1ccc(C(C)(C)c2ccc(NC(=O)c3ccc(C(=O)Nc4ccc(NC(=O)c5ccc(C(*)=O)cc5)cc4)cc3)cc2)cc1} & 0.324 &  & did not build, replacement \\
\path{*Nc1cccc(NC(=O)c2ccc(C(=O)Nc3ccc(NC(=O)c4ccc(C(*)=O)cc4)cc3)c(C)c2)c1} & 0.321 &  & did not build, replacement \\
\path{*NC(=O)c1cccc(C(=O)NNC(=O)c2ccc(C(=O)Nc3ccc(NC(=O)c4ccc(C(=O)Nc5ccc(*)cc5)cc4)cc3)cc2)n1} & 0.320 & 0.347 & replacement \\
\path{*C(=O)c1ccc(C(=O)Nc2ccc(NC(=O)c3ccc4c(c3)C(=O)N(*)C4=O)cc2)cc1} & 0.319 & 0.308 & replacement \\
\end{longtable}
\endgroup